\pdfoutput=1
\documentclass{article}

\PassOptionsToPackage{numbers,sort&compress}{natbib}
\usepackage[preprint]{neurips_2025}
\makeatletter
\renewcommand{\@notice}{}
\makeatother
\usepackage{amsmath}
\usepackage{amssymb}
\usepackage{amsthm}
\usepackage{graphicx}
\usepackage{booktabs}
\usepackage{algorithm}
\usepackage{algorithmic}
\usepackage{url}
\usepackage{enumitem}
\usepackage[colorlinks=true,linkcolor=blue,citecolor=blue,urlcolor=blue]{hyperref}

\allowdisplaybreaks
\newtheorem{theorem}{Theorem}[section]
\newtheorem{lemma}[theorem]{Lemma}

\theoremstyle{definition}

\newcommand{\E}{\mathbb{E}}
\newcommand{\norm}[1]{\left\|#1\right\|}

\newcommand{\K}{\mathcal{K}}
\newcommand{\D}{\mathcal{D}}
\newcommand{\mutwo}{\mu^2}
\newcommand{\sigt}{\tilde\sigma}
\newcommand{\dbar}{\bar d}
\newcommand{\epsbar}{\bar\epsilon}
\newcommand{\F}{\mathcal{F}}
\newcommand{\R}{\mathbb{R}}

\title{Do Compress, Feel Uncompressed:\\ Aggressive Communication Compression\\ via Double Momentum}

\author{%
  Roey Iosub\thanks{Viterbi Faculty of Electrical and Computer Engineering, Technion, Israel.\protect\newline \texttt{roey.iosub@campus.technion.ac.il} and \texttt{kfirylevy@technion.ac.il}.}
  \And
  Kfir Y. Levy\footnotemark[1]
}

\begin{document}

\maketitle

\begin{abstract}
Gradient compression is the standard remedy for the communication bottleneck of distributed training, but it comes at a price that never fades. An unbiased compressor with variance parameter $\omega$ inflates the \emph{leading} term of compressed SGD by a factor of $\sqrt{1+\omega}$, so every bit saved per round is paid back in additional rounds. We show that this price is a consequence of \emph{what} is being compressed. The noise of an unbiased compressor is proportional to the norm of its input. A stochastic gradient has a norm of order $\sigma$ even at the optimum, whereas the estimator of $\mutwo$-SGD, a double-momentum method that couples Anytime averaging with STORM, has an error that decays as $1/t$ and a norm that vanishes at the optimum. We propose \emph{Compressed $\mutwo$-SGD}, in which every worker compresses its own $\mutwo$-SGD estimator and sends a single compressed vector per round, without error feedback or control variates. For smooth convex problems with $M$ workers and $N=MT$ samples, we prove that $\omega$ enters only lower-order terms. The method keeps the optimal $O(1/\sqrt{N})$ rate with compression as aggressive as $\omega=\Theta(\sqrt{N})$ and as many as $M=\Theta(\sqrt{N})$ workers.
For heterogeneous data, where the local estimators no longer vanish at the optimum, we introduce \emph{anchored compression}. Workers compress only the change of their estimator since a periodic full-precision anchor, and the leading term becomes free of both $\omega$ and the heterogeneity. Experiments on MNIST, CIFAR-10 and Tiny ImageNet demonstrate the benefit of our approach.
\end{abstract}

\section{Introduction}

Modern machine learning increasingly relies on distributed training to scale beyond the limits of any single machine \citep{langer2020distributed}. Whether driven by large model sizes, large datasets, or both \citep{hestness2017deep}, distributed stochastic gradient descent (SGD) has become the standard tool for training neural networks at scale \citep{goyal2017accurate}, in principle allowing computation to scale linearly with the number of workers.

In practice, this scaling is rarely achieved, because the per-round exchange of gradients between the workers and the parameter server quickly becomes the dominant bottleneck \citep{zhu2022communication,lin2018deep}. Each worker must transmit a full-precision gradient, and as the number of workers grows, the network rather than compute becomes the limiting resource \citep{lin2018deep,alistarh2017qsgd}.

\paragraph{Compression and its persistent price.}
The common solution is gradient compression. By transmitting a sparsified or quantized approximation of each worker's gradient, the per-round communication can be reduced by orders of magnitude. The price is additional variance. For an unbiased compressor with variance parameter $\omega$, compressed SGD with $M$ workers and $T$ rounds converges at the rate
\[
O\Big(\frac{1+\omega/M}{T} + \frac{\sigma\sqrt{1+\omega}}{\sqrt{MT}}\Big)
\]
\citep[e.g.][]{zukerman2025beyond}, so compression enters the leading term. This cost does not fade as training proceeds, and the reason is simple. An unbiased compressor injects noise that scales with the squared norm of the vector it is given, and a stochastic gradient has a norm of order $\sigma$ even at the optimum. The compressor therefore keeps injecting noise of order $\omega\sigma^2$ until the very last round. In the regime where noise dominates, every factor saved in communication per round is paid back as the same factor in the number of rounds, which limits the practical benefit of aggressive compression.

\paragraph{Estimators that shrink.}
A separate line of work designs stochastic gradient estimators whose error shrinks during training. The $\mutwo$-SGD method of \citet{dahan2025do} combines a STORM-type corrected momentum \citep{cutkosky2019momentum} with Anytime averaging of the query points \citep{cutkosky2019anytime}. The two momenta reinforce each other: averaging makes consecutive query points close, and close query points let the corrected momentum average out its own noise. As a result, the error of the estimator decays as $1/t$, as if the method used a mini-batch of size $t$ at round $t$, which makes $\mutwo$-SGD stable with respect to the step size. $\mutwo$-SGD was introduced and analyzed on a single machine, and its estimator was later used for fault-tolerant distributed training \citep{dahan2024fault}. Its interplay with communication compression has not been studied.

\paragraph{Our observation.}
We observe that this shrinking estimator is precisely what makes $\mutwo$-SGD suited to compression. The error of an unbiased compressor scales with the norm of the vector it compresses. A stochastic gradient keeps a norm of order $\sigma$ even at the optimum, but the norm of the $\mutwo$-SGD estimator shrinks as training progresses: its error vanishes, and so does the gradient it tracks. Compressing the estimator rather than the gradient therefore makes the compression noise fade over time. \emph{Compression noise is only as large as the signal it distorts. Shrink the signal, and the noise shrinks with it.}

Building on this observation, we propose Compressed $\mutwo$-SGD, in which each worker compresses its own $\mutwo$-SGD estimator. The communication pattern is exactly that of compressed SGD, one compressed vector per worker per round. The only change is the vector being compressed. For convex objectives in the homogeneous setting, we show that the compression parameter $\omega$ affects only lower-order terms, so the method retains the leading-order rate of uncompressed distributed SGD. We further extend it to heterogeneous data through an anchored variant that, at the cost of periodic full-precision rounds, attains a leading term free of both $\omega$ and the heterogeneity. Experiments on logistic regression (MNIST) and ResNet-18 (CIFAR-10 and Tiny ImageNet) support these results. Compressed $\mutwo$-SGD stays close to its uncompressed accuracy, and its advantage over compressed SGD grows as compression becomes more aggressive.

\paragraph{Our contributions.} Throughout, $N := MT$ denotes the total number of stochastic samples used by $M$ workers over $T$ rounds.
\begin{itemize}[leftmargin=1.5em,itemsep=2pt,topsep=2pt]
\item \textbf{Compress the estimator, not the gradient.} We propose Compressed $\mutwo$-SGD (Algorithm~\ref{alg:cmu2}), in which every worker keeps its double-momentum estimator locally and compresses it before transmission. The method sends one compressed vector per worker per round, exactly like compressed SGD, and requires no error-feedback buffers, no shift vectors and no additional communication: the server keeps no per-worker state, and the workers store only what $\mutwo$-SGD itself requires.
\item \textbf{Very aggressive compression together with wide parallelism.} For smooth convex problems we prove that $\omega$ enters only lower-order terms of the rate (Theorem~\ref{thm:conv}). Consequently, the optimal rate $O(D\sigt/\sqrt{N})$ is retained while setting, simultaneously, $\omega=\Theta(\sqrt{N})$ \emph{and} $M=\Theta(\sqrt{N})$ (Section~\ref{sec:cmu2}). This holds with a single compressed message per round and without error feedback or shift vectors. Its implications are concrete. The speedup is linear up to $\Theta(\sqrt{N})$ workers, the classical limit of uncompressed mini-batch SGD \citep{dekel2012optimal}, so compression does not narrow the range of useful parallelism. With Rand-$k$ sparsification each worker transmits only a $\Theta(1/\sqrt{N})$ fraction of its coordinates per round. And, under the same protocol of one sample per worker per round, the total uplink communication needed to reach accuracy $\varepsilon$ drops from $O(d/\varepsilon^2)$ coordinates for compressed SGD to $O(d/\varepsilon)$ (Section~\ref{sec:cmu2}).
\item \textbf{A new technique: anchoring meets $\mutwo$ compression.} Under heterogeneous data the local estimators no longer vanish at the optimum, and compression re-enters the leading term. We introduce \emph{anchored compression} (Algorithm~\ref{alg:anchor}), which compresses only the change of each local $\mutwo$-SGD estimator since a periodic full-precision anchor. Here the $\mutwo$ structure pays off a second time: because the query points move slowly and the corrected momentum changes slowly, this change is of order $K/t$ for an anchor period $K$, regardless of the heterogeneity. We prove a leading term that is free of both $\omega$ and the heterogeneity parameter $\xi$ (Theorem~\ref{thm:anchorconv}).
\item \textbf{Strong empirical gains under aggressive compression.} On ResNet-18 with Rand-$1\%$ sparsification (about $57\times$ fewer uplink bits), Compressed $\mutwo$-SGD loses only $1.2$ accuracy points on CIFAR-10 and $2.5$ points on Tiny ImageNet relative to its uncompressed accuracy, against $5.3$ and $6.4$ points for compressed SGD. In the convex setting, an entire training run of Compressed $\mutwo$-SGD at Rand-$0.5\%$ consumes the uplink budget of fewer than four uncompressed rounds. Under heterogeneous data, anchoring improves the final accuracy by up to $11$ points at Rand-$0.5\%$, with the cost of the anchor rounds included.
\end{itemize}

\paragraph{Related work.} Unbiased compressors such as Rand-$k$ sparsification \citep{wangni2018gradient,stich2018sparsified} and QSGD \citep{alistarh2017qsgd} are the standard building blocks of communication-efficient training, while biased compressors are typically combined with error feedback \citep{seide2014onebit,karimireddy2019error,richtarik2021ef21}. To handle heterogeneous data, DIANA compresses differences between local gradients and learned shifts \citep{mishchenko2019distributed}, and MARINA compresses differences of consecutive gradients, combined with occasional full synchronization \citep{gorbunov2021marina}. Whenever the compressed vector contains a fresh stochastic gradient, as in compressed SGD and DIANA, the compression parameter multiplies the noise term of the rate.

Two lines of work keep the compression parameter out of the leading stochastic term, both for non-convex problems. The closest to ours in mechanism is DASHA-MVR \citep{tyurin2023dasha}: every worker maintains a momentum-based variance-reduced (STORM-type) estimator together with a second tracking vector, and sends one compressed difference per round. The guarantee bounds the gradient norm. EF21-SGDM \citep{fatkhullin2023momentum} combines error feedback with momentum and attains a leading term that is free of the compression parameter.

Compared with these methods, our mechanism is simpler. Each worker compresses its STORM-type estimator \emph{directly}, with no tracking vector, shift or error buffer and with a single compressed message per round, and the server combines the messages with Anytime averaging. The compression noise then fades by itself, which yields a last-iterate guarantee. Anchored compression shares with DIANA, MARINA and DASHA the idea of compressing differences. Its novelty lies in pairing periodic full-precision anchors with the slowly changing $\mutwo$-SGD estimator, whose increments shrink at rate $1/t$ in the convex stochastic setting.

\section{Setting}\label{sec:setting}

\subsection{Problem Formulation}

We consider a parameter server and $M$ workers, indexed $m=1,\dots,M$, that solve
\begin{equation}\label{eq:problem}
\min_{x\in\K} f(x) := \E_{z\sim\D}[f(x;z)],
\end{equation}
where $\K\subseteq\R^d$ is a closed convex domain with Euclidean projection $\Pi_\K$, $f(\cdot;z)$ is a differentiable loss function, and $\D$ is an unknown data distribution that every worker can sample from. Because all workers draw from the same distribution, this is the homogeneous distributed setting common in data centers \citep{wang2021cooperative}. At each round $t$, every worker $m$ independently draws a fresh sample $z_{t,m}\sim\D$ and computes an unbiased stochastic gradient
\[
g_{t,m} := \nabla f(x_t; z_{t,m}), \qquad \E[g_{t,m}\,|\,x_t] = \nabla f(x_t), \qquad \forall m\in[M]:=\{1,\dots,M\}.
\]
The samples $z_{t,m}$ drawn at round $t$ are mutually independent across workers and independent of everything computed before round $t$.

\paragraph{Heterogeneous data.} More generally, worker $m$ holds its own loss $f_m(\cdot;z)$ and samples from its own distribution $\D_m$, with local objective $f_m(x):=\E_{z\sim\D_m}[f_m(x;z)]$, and the goal is to minimize $f(x) = \frac{1}{M}\sum_{m=1}^M f_m(x)$, so that
\[
\nabla f(x) = \frac{1}{M}\sum_{m=1}^M \nabla f_m(x).
\]
At round $t$, worker $m$ draws $z_{t,m}\sim\D_m$ and computes the local stochastic gradient $g_{t,m}:=\nabla f_m(x_t;z_{t,m})$, an unbiased estimate of $\nabla f_m(x_t)$, though not of $\nabla f(x_t)$. As before, the samples are independent across workers and across rounds. The homogeneous setting is the special case $f_m(\cdot;z)\equiv f(\cdot;z)$ and $\D_m\equiv\D$. Section~\ref{sec:het} treats the heterogeneous setting.

\paragraph{Compressed communication.}
Communication of full-precision gradients between the workers and the parameter server is a primary bottleneck in large-scale distributed training \citep{lin2018deep}. To reduce the per-round communication cost, each worker applies an unbiased randomized compression operator $C:\R^d\to\R^d$ to its local message before transmission. In compressed SGD this message is the gradient itself,
\begin{equation}\label{eq:compress}
v_{t,m} = C(g_{t,m}).
\end{equation}
The parameter server aggregates the received messages as
\begin{equation}\label{eq:aggregate}
\bar g_t = \frac{1}{M}\sum_{m=1}^{M} v_{t,m},
\end{equation}
performs the projected update
\[
x_{t+1} = \Pi_{\K}(x_t - \eta \bar g_t),
\]
and broadcasts $x_{t+1}$ to all workers, who use it as the query point for the next round. Our method keeps this communication pattern and changes only the vector that is compressed.

\paragraph{Assumptions.} We adopt the $\mutwo$-SGD assumptions of \citet{dahan2025do}, now in the distributed setting. In the homogeneous setting they are imposed on the common data distribution $\D$ and are therefore shared across workers. In the heterogeneous setting, Assumptions \eqref{eq:variance}--\eqref{eq:smoothvar} are imposed on every pair $(f_m,\D_m)$. Expectations are taken over $z$.

\textbf{Assumption (Bounded domain).} There exists $D>0$ such that
\begin{equation}\label{eq:domain}
\|x-y\|\le D \qquad \forall x,y\in\K.
\end{equation}
\textbf{Assumption (Bounded variance).} There exists $\sigma\ge 0$ such that for each $x\in\K$
\begin{equation}\label{eq:variance}
\E\norm{\nabla f(x;z) - \nabla f(x)}^2 \le \sigma^2.
\end{equation}
\textbf{Assumption ($f(\cdot;z)$ is $L$-smooth).} There exists $L>0$ such that for every $x,y\in\K$ and for all $z$
\begin{equation}\label{eq:smooth}
\|\nabla f(x;z) - \nabla f(y;z)\| \le L\|x-y\|.
\end{equation}
\textbf{Assumption (Bounded smoothness variance).} There exists $\sigma_L\in[0,L]$ such that for every $x,y\in\K$
\begin{equation}\label{eq:smoothvar}
\E\|(\nabla f(x;z) - \nabla f(x)) - (\nabla f(y;z) - \nabla f(y))\|^2 \le \sigma_L^2\|x-y\|^2.
\end{equation}
\textbf{Assumption (Interior minimizer).} $f$ is $L$-smooth on $\R^d$ and has an unconstrained minimizer $x^*\in\arg\min_{x\in\R^d} f(x)$ that lies in $\K$:
\begin{equation}\label{eq:interior}
x^*\in\K, \qquad \nabla f(x^*) = 0.
\end{equation}
In particular, $x^*$ also solves \eqref{eq:problem}. Assumption~\eqref{eq:smoothvar} always holds with $\sigma_L\le L$ by \eqref{eq:smooth}, and it is the assumption that lets a corrected momentum reduce variance. It is standard for STORM-type methods. Assumption~\eqref{eq:interior} is used only through the self-bounding property $\|\nabla f(x)\|^2\le 2L(f(x)-f(x^*))$ (Lemma~\ref{lem:selfbound}), which is what makes the gradient, and with it the compressed vector, vanish at the optimum. For heterogeneous data we will additionally use:

\textbf{Assumption (Bounded heterogeneity).} There exists $\xi\ge 0$ such that for all $x\in\K$
\begin{equation}\label{eq:het}
\frac{1}{M}\sum_{m=1}^{M}\norm{\nabla f_m(x) - \nabla f(x)}^2 \le \xi^2.
\end{equation}

\subsection{Compressed Gradients}

With the growing computational demands of modern machine learning, communication has become a major bottleneck in distributed optimization. Gradient compression techniques, including sparsification (e.g.\ Rand-$k$ of \citet{stich2018sparsified}) and quantization (e.g.\ QSGD of \citet{alistarh2017qsgd}), aim to mitigate this cost while preserving the convergence behavior of the uncompressed algorithm.
We consider the standard class of $\omega$-unbiased compressors, i.e., randomized operators $C:\R^d\to\R^d$ such that, for some $\omega\ge 0$ and all $x\in\R^d$,
\begin{equation}\label{eq:unbiased}
\E[C(x)] = x, \qquad \E\|C(x)-x\|^2 \le \omega\|x\|^2,
\end{equation}
where the expectations are taken over the internal randomness of $C(\cdot)$, which is assumed to be mutually independent across workers and across iterations, and independent of the sampling randomness. The parameter $\omega\ge 0$ governs the compression-accuracy trade-off. Setting $\omega=0$ corresponds to exact communication, while larger $\omega$ permits more aggressive (and cheaper) compression at the cost of a higher per-message variance. For example, Rand-$k$, which keeps $k$ uniformly chosen coordinates and rescales them by $d/k$, satisfies \eqref{eq:unbiased} with $\omega=d/k-1$ and costs a $k/d=1/(1+\omega)$ fraction of a full message.

The feature of \eqref{eq:unbiased} that drives this paper is that the injected noise is \emph{relative}: it is proportional to the squared norm of the compressed vector. A compressor is harmless when it is handed a small vector, and the design question becomes which vector to hand it.

\subsection{Building Blocks: Anytime-GD, STORM and $\mutwo$-SGD}\label{sec:blocks}

Our method compresses the estimator of $\mutwo$-SGD \citep{dahan2025do}. We describe its two ingredients and the way they interlock, since this interlocking is exactly what our analysis exploits. For positive weights $\{\alpha_t\}$ we write $\alpha_{1:t}:=\sum_{\tau=1}^t\alpha_\tau$. In this subsection there is a single worker and we drop the index $m$.

\paragraph{Anytime-GD: averaging that slows down the queries.} Anytime-GD \citep{cutkosky2019anytime} maintains two sequences. The sequence $\{w_t\}$ runs a projected gradient method with weighted steps, $w_{t+1} = \Pi_\K(w_t - \eta\alpha_t g_t)$, while the gradients $g_t$ are queried at the \emph{weighted averages}
\[
x_t = \frac{1}{\alpha_{1:t}}\sum_{\tau=1}^t \alpha_\tau w_\tau, \qquad\text{equivalently}\qquad x_{t} = \frac{\alpha_{1:t-1}}{\alpha_{1:t}}x_{t-1} + \frac{\alpha_{t}}{\alpha_{1:t}}w_{t}.
\]
Anytime-GD has two features that matter to us. First, for convex $f$ it turns regret into a guarantee for the \emph{last} query point (Theorem~\ref{thm:anytime}):
\[
\alpha_{1:t}\big(f(x_t)-f(x^*)\big)\le \sum_{\tau=1}^t\alpha_\tau\langle\nabla f(x_\tau), w_\tau-x^*\rangle .
\]
Second, the queries move slowly. With $\alpha_t=t+1$, each new average gives weight $\alpha_t/\alpha_{1:t}=O(1/t)$ to the new point, so that (Lemma~\ref{lem:xdiff})
\[
\|x_t - x_{t-1}\| \le \frac{4D}{\alpha_{t-1}} = \frac{4D}{t}.
\]

\paragraph{STORM: a momentum that corrects itself.} STORM \citep{cutkosky2019momentum} maintains an estimator $d_t$ of $\nabla f(x_t)$. A fresh sample $z_t$ is used at both the current and the previous query point, $g_t=\nabla f(x_t;z_t)$ and $\tilde g_{t-1}=\nabla f(x_{t-1};z_t)$, and
\[
d_t = g_t + (1-\beta_t)(d_{t-1} - \tilde g_{t-1}) = \beta_t\, g_t + (1-\beta_t)\big(d_{t-1} + g_t - \tilde g_{t-1}\big).
\]
The second form reveals the mechanism: $d_t$ averages the fresh gradient with the previous estimate \emph{transported} to the new query point by the correction $g_t-\tilde g_{t-1}$. Standard momentum averages gradients taken at different points and pays a bias for it. The correction removes this bias. Writing $\epsilon_t := d_t-\nabla f(x_t)$, the error obeys
\[
\epsilon_t = (1-\beta_t)\,\epsilon_{t-1} + \zeta_t,\qquad \zeta_t := \beta_t\big(g_t - \nabla f(x_t)\big) + (1-\beta_t)\Big[\big(g_t-\tilde g_{t-1}\big) - \big(\nabla f(x_t) - \nabla f(x_{t-1})\big)\Big],
\]
where $\zeta_t$ has zero mean given the past and $\E\|\zeta_t\|^2\le 2\beta_t^2\sigma^2 + 2(1-\beta_t)^2\sigma_L^2\,\E\|x_t-x_{t-1}\|^2$ by \eqref{eq:variance} and \eqref{eq:smoothvar}. The old error is contracted by $(1-\beta_t)$, and the fresh error is small \emph{provided the queries move slowly}.

\paragraph{$\mutwo$-SGD: two momenta that reinforce each other.} $\mutwo$-SGD feeds the STORM estimator into Anytime-GD, that is $w_{t+1}=\Pi_\K(w_t-\eta\alpha_t d_t)$, with $\alpha_t=t+1$ and $\beta_t=1/\alpha_t$. Each momentum supplies exactly what the other needs. Anytime averaging makes the queries slow, $\|x_t-x_{t-1}\|=O(D/t)$, which makes the STORM innovations small: since $1-\beta_t=\alpha_{t-1}/\alpha_t$, we get $\E\|\zeta_t\|^2\le \sigt^2/\alpha_t^2$ with
\[
\sigt^2 := 2\sigma^2+32D^2\sigma_L^2 .
\]
For the same reason, the error recursion telescopes into $\alpha_t\epsilon_t = \alpha_{t-1}\epsilon_{t-1}+\alpha_t\zeta_t$: the weighted error $\alpha_t\epsilon_t$ is a sum of $t$ uncorrelated terms, each of second moment $O(\sigt^2)$. Hence (Lemma~\ref{lem:mu2})
\begin{equation}\label{eq:shrink}
\E\|d_t - \nabla f(x_t)\|^2 \le \frac{\sigt^2}{\alpha_t}.
\end{equation}
In words: averaging slows the queries down, and slow queries let the corrected momentum average out its own noise. The error \eqref{eq:shrink} decays as if the method had access to a mini-batch of size $t$ at round $t$, although it draws a single sample per round. This is the shrinking-error property responsible for the stability of $\mutwo$-SGD \citep{dahan2025do}, and it is the property we put to work for compression. By \eqref{eq:shrink},
\[
\E\|d_t\|^2\le \frac{2\sigt^2}{\alpha_t} + 2\,\E\|\nabla f(x_t)\|^2 ,
\]
so the norm of the $\mutwo$-SGD estimator vanishes as $x_t\to x^*$, whereas $\E\|g_t\|^2\ge \E\|g_t - \nabla f(x_t)\|^2$ does not.\footnote{The price is a second gradient evaluation per sample, at $x_{t-1}$, and storing $x_{t-1}$ and $d_{t-1}$ locally. Neither affects communication.}

\paragraph{A remark on initialization.} The first estimator must be the plain stochastic gradient, $d_1=g_1$, since there is nothing yet to correct. We encode this by setting $\beta_1=1$ and $\beta_t=1/\alpha_t$ for $t\ge2$. With $\beta_1=1/\alpha_1=1/2$ and $d_0=0$ one would instead obtain $d_1=g_1/2$, a biased estimator whose bias $-\nabla f(x_1)/\alpha_t$ persists in all later rounds and is shared by all workers.

\section{Compressed $\mutwo$-SGD}

In this section we present Compressed $\mutwo$-SGD, a distributed stochastic optimization method that combines gradient compression with the double-momentum mechanism of \citet{dahan2025do}. The central observation driving our design is that the shrinking-error property of $\mutwo$-SGD, the feature responsible for its stability with respect to the step size, is exactly what makes it well suited to compression. The error of an unbiased compressor scales with the norm of the vector it compresses \eqref{eq:unbiased}, and unlike a stochastic gradient, the $\mutwo$-SGD estimator has a norm that shrinks as training progresses. Compressing the estimator therefore produces compression noise that fades over time, rather than a fixed noise floor.

We begin by reviewing compressed SGD, the baseline whose leading term this observation improves (Section~\ref{sec:csgd}). We then introduce Compressed $\mutwo$-SGD and show that compression affects only the lower-order terms of its rate (Section~\ref{sec:cmu2}). This argument relies on two properties: all workers share the minimizer, and the compressor is unbiased. Section~\ref{sec:het} shows how to keep the guarantee when the first property fails, by compressing differences from a periodic anchor.

\subsection{Compressed SGD}\label{sec:csgd}

A straightforward way to reduce the communication cost of distributed SGD is to compress each worker's stochastic gradient before transmission. At round $t$, worker $m$ computes $g_{t,m} = \nabla f(x_t; z_{t,m})$ and sends $v_{t,m} = C(g_{t,m})$, and the parameter server forms
\[
\bar v_t = \frac{1}{M}\sum_{m=1}^{M} v_{t,m}, \qquad x_{t+1} = \Pi_\K(x_t - \eta\bar{v}_t),
\]
where $C(\cdot)$ is an unbiased compressor. Unbiasedness ensures that $\E[\bar v_t\,|\,x_t] = \nabla f(x_t)$, so the aggregated message is a valid stochastic gradient. However, each compressed message carries extra variance by definition \eqref{eq:unbiased}: the compressor injects noise that scales with the squared norm of the gradient being compressed, and therefore
\[
\E\big[\|\bar v_t - \nabla f(x_t)\|^2\,\big|\,x_t\big] \le \frac{(1+\omega)\sigma^2}{M} + \frac{\omega}{M}\|\nabla f(x_t)\|^2.
\]
Averaging across $M$ workers reduces this noise by a factor of $M$, but does not eliminate it: even at $x_t=x^*$ the compressed gradient carries variance of order $(1+\omega)\sigma^2/M$. Under standard assumptions, this leads to the convergence rate \citep{zukerman2025beyond}
\begin{equation}\label{eq:csgd}
\E[f(\hat x_T) - f(x^*)] = O\left(\frac{LD^2(1+\omega/M)}{T} + \frac{D\sigma\sqrt{1+\omega}}{\sqrt{MT}}\right),
\end{equation}
where $\hat x_T$ is the average of the iterates. Here $\omega$ enters the dominant $O(1/\sqrt{T})$ term: more aggressive compression inflates the leading-order error, for every fixed $M$. It is instructive to count bits. By \eqref{eq:csgd}, reaching accuracy $\varepsilon$ requires $N\approx D^2\sigma^2(1+\omega)/\varepsilon^2$ samples, and with Rand-$k$ each message costs a $1/(1+\omega)$ fraction of the full vector. The \emph{total} number of transmitted coordinates is therefore about $dD^2\sigma^2/\varepsilon^2$, whatever the value of $\omega$. In the noise-dominated regime, compressing the gradient merely trades bits for rounds. This is the key weakness our method addresses.

\subsection{Compressing the $\mutwo$-SGD Estimator}\label{sec:cmu2}

$\mutwo$-SGD, proposed by \citet{dahan2025do}, is a double-momentum method combining Anytime-GD \citep{cutkosky2019anytime} and STORM \citep{cutkosky2019momentum} (Section~\ref{sec:blocks}). Its STORM estimator has an error that decays as $\sigt^2/t$, the property that makes $\mutwo$-SGD stable with respect to the step size. We use the same property for compression: instead of compressing stochastic gradients, each worker compresses its own STORM estimator.

\paragraph{The algorithm.} At round $t$, worker $m$ draws a fresh sample $z_{t,m}\sim\D$ and evaluates its gradient at the current and at the previous query point, both on the same sample,
\[
g_{t,m} = \nabla f(x_t; z_{t,m}), \qquad \tilde g_{t-1,m} = \nabla f(x_{t-1}; z_{t,m}),
\]
and updates its local recursive estimator
\[
d_{t,m} = g_{t,m} + (1-\beta_t)(d_{t-1,m} - \tilde g_{t-1,m}).
\]
Since the compression error is at most $\omega\|d_{t,m}\|^2$ by \eqref{eq:unbiased}, and $d_{t,m}$ shrinks as $x_t$ approaches $x^*$, compressing $d_{t,m}$ rather than $g_{t,m}$ yields compression noise that fades during training.

The compressed message $v_{t,m} = C(d_{t,m})$ is then transmitted to the parameter server, which aggregates across workers,
\[
\dbar_t = \frac{1}{M}\sum_{m=1}^{M} C(d_{t,m}),
\]
and performs an Anytime-GD update with projection on the aggregate, with $\alpha_{1:t} = \sum_{\tau=1}^t\alpha_\tau$:
\[
w_{t+1} = \Pi_{\K}(w_t - \eta\alpha_t\dbar_t), \qquad x_{t+1} = \frac{\alpha_{1:t}}{\alpha_{1:t+1}}x_t + \frac{\alpha_{t+1}}{\alpha_{1:t+1}}w_{t+1}.
\]
The new query point $x_{t+1}$ is broadcast to all workers, who also retain $x_t$ locally for use in the next round's evaluation of $\tilde g_{t,m}$, as specified in Algorithm~\ref{alg:cmu2}.

Two design choices are worth noting. First, the momentum is kept \emph{locally} and the compressor is applied \emph{after} it: each worker's STORM recursion is driven by its own exact past estimates, never by compressed ones, so the compression noise does not accumulate inside the estimator. Second, the server is stateless with respect to compression: it simply averages what it receives, exactly as in compressed SGD. The two momenta are thus split between the two sides: the corrected momentum lives at the workers, and the Anytime averaging lives at the server.

Theorem~\ref{thm:error} bounds the error of the aggregated estimator and Theorem~\ref{thm:conv} turns this bound into a convergence rate.

\begin{algorithm}[t]
\caption{Compressed $\mutwo$-SGD}\label{alg:cmu2}
\begin{algorithmic}[1]
\STATE \textbf{Input:} initial point $x_1\in\K$, step size $\eta$, unbiased compressor $C$, weights $\{\alpha_t\}_t$, corrected-momentum weights $\{\beta_t\}_t$ with $\beta_1=1$. Set $d_{0,m}=0$, $x_0 = x_1$, $w_1 = x_1$.
\FOR{$t=1$ \TO $T$}
\STATE The server broadcasts $x_t$ to the workers $m=1,\dots,M$
\FOR{$m=1$ \TO $M$ \textbf{in parallel}}
\STATE Sample $z_{t,m}\sim\D$
\STATE Compute $g_{t,m} = \nabla f(x_t; z_{t,m})$
\STATE Compute $\tilde g_{t-1,m} = \nabla f(x_{t-1}; z_{t,m})$
\STATE Compute $d_{t,m} = g_{t,m} + (1-\beta_t)(d_{t-1,m} - \tilde g_{t-1,m})$ \hfill $\triangleright$ $d_{1,m}=g_{1,m}$, since $\beta_1=1$
\STATE Send $C(d_{t,m})$ to the server
\ENDFOR
\STATE Server computes $\dbar_t = \frac{1}{M}\sum_{m=1}^{M} C(d_{t,m})$
\STATE Server computes $w_{t+1} = \Pi_{\K}(w_t - \eta\alpha_t\dbar_t)$
\STATE Server updates the query point $x_{t+1} = \frac{\alpha_{1:t}}{\alpha_{1:t+1}}x_t + \frac{\alpha_{t+1}}{\alpha_{1:t+1}}w_{t+1}$
\ENDFOR
\STATE \textbf{Output:} $x_{T}$
\end{algorithmic}
\end{algorithm}

\begin{theorem}[Error of the aggregated estimator]\label{thm:error}
Let $\K$ be convex with diameter $D$ and let assumptions \eqref{eq:domain}, \eqref{eq:variance}, \eqref{eq:smooth} and \eqref{eq:smoothvar} hold. Let $C(\cdot)$ be an $\omega$-unbiased compressor, and let $\alpha_t = t+1$, $\beta_1=1$ and $\beta_t=1/\alpha_t$ for $t\ge2$. Then for every $t\ge 1$, Algorithm~\ref{alg:cmu2} guarantees
\[
\E\|\epsbar_t\|^2 := \E\norm{\frac{1}{M}\sum_{m=1}^{M} C(d_{t,m}) - \nabla f(x_t)}^2 \le \frac{\sigt^2(2\omega+1)}{M\alpha_t} + \frac{2\omega}{M}\,\E\|\nabla f(x_t)\|^2.
\]
\end{theorem}

\paragraph{Interpretation.} The error splits into a \emph{statistical} part and a \emph{compression} part. Without compression ($\omega=0$) only $\sigt^2/(M\alpha_t)$ remains: this is the $\mutwo$-SGD error \eqref{eq:shrink}, further reduced by averaging over $M$ independent workers. Compression multiplies this decaying term by $(2\omega+1)$ and adds a term proportional to $\|\nabla f(x_t)\|^2$. Both vanish along the trajectory: the first as $t\to\infty$, and the second as $x_t\to x^*$ under \eqref{eq:interior}. Thus, unlike compressed SGD, the compression-induced error does not persist as a fixed floor. The two terms are also harmless for the rate, each for its own reason. The factor $(2\omega+1)$ multiplies a variance that already decays as $1/t$. And the gradient term is absorbed by smoothness: through the self-bounding property $\|\nabla f(x_t)\|^2\le2L(f(x_t)-f(x^*))$, it acts as if the smoothness constant were inflated from $L$ to $L(1+2\omega/M)$. Both effects reach only the $1/T$ terms of the rate.

\emph{Proof sketch.} Write $\epsilon_{t,m}:=d_{t,m}-\nabla f(x_t)$ and decompose
\[
\epsbar_t = \underbrace{\frac{1}{M}\sum_{m=1}^M\big(C(d_{t,m})-d_{t,m}\big)}_{\text{compression noise}} \;+\; \underbrace{\frac{1}{M}\sum_{m=1}^M \epsilon_{t,m}}_{\text{statistical error}} .
\]
Conditioned on the local estimators, the compression noises have zero mean and are independent across workers. The two parts are therefore orthogonal, and the first has second moment at most $\frac{\omega}{M^2}\sum_m\E\|d_{t,m}\|^2$. The local errors are uncorrelated across workers (Lemma~\ref{lem:cross}), so the second part is at most $\sigt^2/(M\alpha_t)$ by \eqref{eq:shrink}. Finally, $\|d_{t,m}\|^2\le 2\|\epsilon_{t,m}\|^2+2\|\nabla f(x_t)\|^2$. The full proof is in Appendix~\ref{app:thm31}.

\begin{theorem}[Compressed $\mutwo$-SGD guarantee]\label{thm:conv}
Let $f$ be convex, let the assumptions of Theorem~\ref{thm:error} and \eqref{eq:interior} hold with $\alpha_t = t+1$, $\beta_1=1$ and $\beta_t=\frac{1}{\alpha_t}$ for $t\ge2$, and set
\[
\eta = \min\left\{\frac{1}{24TL},\ \frac{M}{24TL\omega},\ \frac{D}{T\sigt}\sqrt{\frac{M}{2(2\omega+1)}}\right\}
\]
(the second entry is absent when $\omega=0$). Then Algorithm~\ref{alg:cmu2} guarantees
\[
\E[f(x_T) - f(x^*)] \le \frac{48D^2L}{T} + \frac{48D^2L\omega}{TM} + \frac{3D\sigt\sqrt{2(2\omega+1)}}{T\sqrt{M}} + \frac{8D\sigt}{\sqrt{TM}}.
\]
\end{theorem}

\paragraph{Interpretation.} The two terms that depend on $\omega$ decay as $O(\frac{1}{T})$, while the leading term $\frac{8D\sigt}{\sqrt{TM}}$ decays as $O(\frac{1}{\sqrt{T}})$ and does not depend on $\omega$. For large enough $T$, Compressed $\mutwo$-SGD therefore converges at the same $O(\frac{1}{\sqrt{MT}})$ rate as uncompressed distributed SGD, and the entire cost of compression is confined to lower-order terms. One can compress aggressively and pay only a lower-order penalty, in exchange for a large reduction in per-round communication. This contrasts with compressed SGD \eqref{eq:csgd}, where $\omega$ inflates the leading term. Two further features are worth noting. The guarantee holds for the last query point $x_T$, the point the server already holds, with no additional averaging. And the step size is of order $1/T$ for a wide range of parameters, a manifestation of the stability of $\mutwo$-SGD: the effective step $\eta\alpha_t$ grows linearly in $t$, which the shrinking error \eqref{eq:shrink} makes affordable.

How large may $\omega$ be before it is felt? The natural parameters of the problem are the number of machines $M$ and the total number of samples $N=MT$. Substituting $T=N/M$, the bound of Theorem~\ref{thm:conv} reads
\begin{equation}\label{eq:MN}
\E[f(x_T) - f(x^*)] \le \frac{48D^2L\,M}{N} + \frac{48D^2L\,\omega}{N} + \frac{3D\sigt\sqrt{2(2\omega+1)M}}{N} + \frac{8D\sigt}{\sqrt{N}} .
\end{equation}
The last term is the statistical rate of $N$ samples, the rate a single machine would get from all $N$ samples. The other three terms are the price of distributing and compressing the work: the first grows with the number of machines $M$, the second with the compression level $\omega$, and the third with both. Up to a constant factor, distribution and compression therefore cost nothing as long as each of these three terms stays below the statistical term. Writing $c:=\frac{\sigt}{6DL}$, the first two terms stay below it exactly when $M\le c\sqrt{N}$ and $\omega\le c\sqrt{N}$. For the third term it suffices that $\omega$ is smaller than the number of rounds $T=N/M$.\footnote{If $(\omega+1)M\le N$, then $(2\omega+1)M\le 2(\omega+1)M\le 2N$, so the third term is at most $3D\sigt\sqrt{4N}/N=6D\sigt/\sqrt{N}$.} Hence, if
\begin{equation}\label{eq:regime}
M\le c\sqrt{N} \qquad\text{and}\qquad \omega\le\min\Big\{c\sqrt{N},\ \frac{N}{M}-1\Big\},
\end{equation}
each of the first three terms of \eqref{eq:MN} is at most the last one, and
\[
\E[f(x_T)-f(x^*)]\le \frac{32D\sigt}{\sqrt{N}} .
\]
In words, both the number of machines and the compression level can grow like $\sqrt{N}$ while the rate changes only by a constant factor. The condition $\omega\le T-1$ adds little: when $c\le\frac12$ it already follows from the other two.\footnote{If $c\le\frac12$, then $M\le\sqrt{N}/2$, so $T=N/M\ge2\sqrt{N}$, while $\omega+1\le\sqrt{N}/2+1\le2\sqrt{N}$.} For example, taking both $M$ and $\omega$ equal to $\min\{c,\frac12\}\sqrt{N}$, rounded down, satisfies \eqref{eq:regime}. In that case $\Theta(\sqrt{N})$ workers, each compressing with $\omega=\Theta(\sqrt{N})$, reach the rate $O(D\sigt/\sqrt{N})$ of a single machine that runs $\mutwo$-SGD on all $N$ samples at full precision. Adding machines does not reduce how much each of them may compress, throughout the range $M\lesssim\sqrt{N}$ in which distributed SGD speeds up linearly.

The rate $D\sigt/\sqrt{N}$ is the minimax-optimal rate $D\sigma/\sqrt{N}$ with $\sigma$ replaced by $\sigt$. The difference is the price of the corrected momentum, which relies on assumption \eqref{eq:smoothvar}, and it is only a constant factor when $\sigma_L\lesssim\sigma/D$.

\paragraph{Implications.} The range \eqref{eq:regime} has two consequences.

\emph{(i) Parallelism is not sacrificed.} The speedup is linear in $M$ up to $M=\Theta(\sqrt{N})$, which is the classical limit for uncompressed mini-batch SGD \citep{dekel2012optimal}. Compression, even at $\omega=\Theta(\sqrt N)$, does not shrink this range.

\emph{(ii) The total uplink drops by a factor of order $1/\varepsilon$.} Reaching accuracy $\varepsilon$ requires $N=\Theta(D^2\sigt^2/\varepsilon^2)$ samples. Each message costs about $d/(1+\omega)$ coordinates, so with the largest admissible $\omega\approx c\sqrt{N}=\Theta(\sigt^2/(L\varepsilon))$ the total uplink volume is $N d/(1+\omega)=O(d\,LD^2/\varepsilon)$ coordinates (as long as $\omega\le d-1$, so that $k\ge1$). In contrast, when both methods draw one sample per worker per round, the bound \eqref{eq:csgd} for compressed SGD requires $O(d\,D^2\sigma^2/\varepsilon^2)$ coordinates at any $\omega$ (Section~\ref{sec:csgd}). Compressing the estimator thus turns compression from a trade between bits and rounds into a genuine saving in total uplink, by a factor of order $\sigma^2/(L\varepsilon)$.

\emph{Proof sketch of Theorem~\ref{thm:conv}.} The proof has three steps.

\emph{Step 1: from the last iterate to regret.} The Anytime guarantee gives $\alpha_{1:T}(f(x_T)-f(x^*))\le\sum_t\alpha_t\langle\nabla f(x_t),w_t-x^*\rangle$. We split $\nabla f(x_t)=\dbar_t+(\nabla f(x_t)-\dbar_t)$ and treat the two resulting sums separately.

\emph{Step 2: the regret of the $w$-sequence produces only $1/T$ terms.} Since $w_t$ runs projected gradient descent on the linear losses $\langle\alpha_t\dbar_t,\cdot\rangle$, its regret is at most $\frac{D^2}{2\eta}+\eta\sum_t\alpha_t^2\big(\|\epsbar_t\|^2+\|\nabla f(x_t)\|^2\big)$. Theorem~\ref{thm:error} controls $\E\|\epsbar_t\|^2$, and the self-bounding property turns every $\|\nabla f(x_t)\|^2$, including the one created by compression, into $2L(f(x_t)-f(x^*))$, which is absorbed into the left-hand side once $\eta\lesssim 1/(TL(1+\omega/M))$. With $\eta$ of order $1/T$, all of these contributions are of order $1/T$.

\emph{Step 3: the linear term produces the leading term, and $\omega$ never reaches it.} The remaining sum is $\sum_t\alpha_t\langle\nabla f(x_t)-\dbar_t,w_t-x^*\rangle$. The round-$t$ compression noise has zero mean given the local estimators and $w_t$, which is fixed before round $t$. Its contribution therefore vanishes in expectation (Lemma~\ref{lem:unbiased}). What remains is the averaged statistical error, which is \emph{not} zero-mean given the past, because the estimator has memory. It is bounded by Cauchy--Schwarz and \eqref{eq:shrink}, giving $\sum_t\alpha_t D\sigt/\sqrt{M\alpha_t}=O(D\sigt T^{3/2}/\sqrt{M})$. Dividing by $\alpha_{1:T}\ge T^2/2$ gives $8D\sigt/\sqrt{MT}$.

The recursion in $f(x_t)-f(x^*)$ is closed by Lemma~\ref{lem:seq}, and $\eta$ balances the remaining terms. In summary, compression is felt only through second moments, which are multiplied by the small step size, while the first-order term, the one that sets the rate, sees only the statistical error. The full proof of Theorem~\ref{thm:conv} is in Appendix~\ref{app:thm32}.

Both theorems rely on the two properties named at the start of this section. A shared minimizer makes every local estimator vanish near $x^*$, and with it the compression error. Unbiasedness makes the compression noise zero-mean, so it averages across workers and drops out of the linear term of the analysis. The next section relaxes the first property.

\section{Anchored Compression for Heterogeneous Data}\label{sec:het}

The first property holds in the homogeneous setting, but not when workers hold different data. This section treats the heterogeneous setting of Section~\ref{sec:setting}, in which worker $m$ samples from its own distribution $\D_m$ and holds the local objective $f_m$, with $f = \frac{1}{M}\sum_m f_m$. We first quantify what Algorithm~\ref{alg:cmu2} loses (Section~\ref{sec:hetprice}). We then introduce \emph{anchored compression}, which restores a leading term that is free of both the compression and the heterogeneity (Section~\ref{sec:anchor}).

\subsection{The Price of Heterogeneity}\label{sec:hetprice}

Suppose that the bounded heterogeneity assumption \eqref{eq:het} holds. Running Algorithm~\ref{alg:cmu2} with the local gradients $g_{t,m}=\nabla f_m(x_t;z_{t,m})$, $z_{t,m}\sim\D_m$, and repeating the analysis of Theorems~\ref{thm:error} and~\ref{thm:conv} (Appendix~\ref{app:proofs}), the error bound becomes
\begin{equation}\label{eq:heterror}
\E\|\epsbar_t\|^2 \le \frac{\sigt^2(2\omega+1)}{M\alpha_t} + \frac{2\omega}{M}\xi^2 + \frac{2\omega}{M}\E\norm{\nabla f(x_t)}^2,
\end{equation}
and the guarantee becomes
\begin{equation}\label{eq:hetconv}
\E\left[f(x_T) - f(x^*)\right] \le \frac{48D^2L}{T} + \frac{48D^2L\omega}{TM} + \frac{3D\sigt\sqrt{2(2\omega+1)}}{T\sqrt{M}} + \frac{8D(\sigt + \sqrt{\omega}\xi)}{\sqrt{TM}},
\end{equation}
where the step size of Theorem~\ref{thm:conv} is additionally capped by $\frac{D}{2\xi}\sqrt{\frac{M}{\omega T^{3}}}$.
The term $\frac{8D\xi\sqrt{\omega}}{\sqrt{TM}}$ is added to the bound, so compression is no longer free in the leading term. The reason is that each worker compresses its own estimator $d_{t,m}$, which tracks its local gradient $\nabla f_m(x_t)$. Under heterogeneity the local gradients do not vanish at $x^*$, even though their average does, and the compression error settles at $\frac{2\omega\xi^2}{M}$ instead of decaying.

\subsection{Anchored Differences}\label{sec:anchor}

Algorithm~\ref{alg:anchor} removes this term by compressing the difference between the current estimator and a periodic full-precision anchor, rather than the estimator itself. At $t=1$ and every $K$ rounds thereafter, each worker sends $d_{t,m}$ at full precision and both sides store it as the anchor $d_{t_a,m}$. In between, the worker sends $C(d_{t,m} - d_{t_a,m})$ and the server adds the average of these messages to the averaged anchor $\dbar_{t_a}=\frac1M\sum_m d_{t_a,m}$. Compressing $d_{t,m}$ directly is costly because it tracks the local gradient $\nabla f_m(x_t)$, which stays large under heterogeneity. The difference $d_{t,m} - d_{t_a,m}$ reflects only how much the estimator has changed since the last anchor point, which decreases as training progresses and does not depend on $\xi$.

Why is this difference small? Here the $\mutwo$ structure pays off a second time. Between consecutive rounds, the estimator changes for two reasons: the query point moves, by $O(D/t)$ thanks to Anytime averaging, and the corrected momentum absorbs a new sample with weight $\beta_t=O(1/t)$. Both changes are of order $1/t$, so over the at most $K$ rounds since the last anchor the estimator changes by $O(K/t)$, independently of $\xi$. The anchor carries the large heterogeneous component $\nabla f_m$ exactly, and the compressor only sees a small, shrinking residual. Note also that the server needs to store only the \emph{average} anchor $\dbar_{t_a}$, a single vector, so anchoring adds no per-worker state at the server.

\begin{algorithm}[t]
\caption{Compressed $\mutwo$-SGD with anchored differences}\label{alg:anchor}
\begin{algorithmic}[1]
\STATE \textbf{Input:} initial point $x_1\in\K$, step size $\eta$, unbiased compressor $C$, weights $\{\alpha_t\}_t$, corrected-momentum weights $\{\beta_t\}_t$ with $\beta_1=1$, anchor period $K$. Set $w_1 = x_1$, $d_{0,m}=0$, $x_0 = x_1$. The index $t_a$ marks the last anchor round.
\FOR{$t=1$ \TO $T$}
\FOR{$m=1$ \TO $M$ \textbf{in parallel}}
\STATE Sample $z_{t,m}\sim\D_m$
\STATE Compute $g_{t,m} = \nabla f_m(x_t; z_{t,m})$
\STATE Compute $\tilde g_{t-1,m} = \nabla f_m(x_{t-1}; z_{t,m})$
\STATE Compute $d_{t,m} = g_{t,m} + (1-\beta_t)(d_{t-1,m} - \tilde g_{t-1,m})$ \hfill $\triangleright$ local estimator of $\nabla f_m(x_t)$
\IF{$t \bmod K = 0$ or $t = 1$}
\STATE Update the anchor $d_{t_a,m} = d_{t,m}$ (and $t_a = t$) \hfill $\triangleright$ anchor round
\STATE Set $v_{t,m} = d_{t,m}$ \hfill $\triangleright$ full precision
\ELSE
\STATE Compute $v_{t,m} = C(d_{t,m} - d_{t_a,m})$ \hfill $\triangleright$ compressed difference
\ENDIF
\STATE Send $v_{t,m}$ to the server
\ENDFOR
\IF{$t \bmod K = 0$ or $t = 1$}
\STATE Server computes $\dbar_t = \frac{1}{M}\sum_{m=1}^{M} v_{t,m}$ and stores $\dbar_{t_a} = \dbar_t$
\ELSE
\STATE Server computes $\dbar_t = \dbar_{t_a} + \frac{1}{M}\sum_{m=1}^{M} v_{t,m}$
\ENDIF
\STATE Server computes $w_{t+1} = \Pi_{\K}(w_t - \eta\alpha_t\dbar_t)$
\STATE Server updates the query point $x_{t+1} = \frac{\alpha_{1:t}}{\alpha_{1:t+1}}x_t + \frac{\alpha_{t+1}}{\alpha_{1:t+1}}w_{t+1}$ and broadcasts it
\ENDFOR
\STATE \textbf{Output:} $x_{T}$
\end{algorithmic}
\end{algorithm}

\begin{theorem}[Error of the anchored estimator]\label{thm:anchorerror}
Let $\K$ be convex with diameter $D$, let assumptions \eqref{eq:domain} to \eqref{eq:smoothvar} hold for every $f_m$, and let $\alpha_t = t+1$, $\beta_1=1$ and $\beta_t = 1/\alpha_t$ for $t\ge2$. Then for every $t\ge 1$, Algorithm~\ref{alg:anchor} guarantees
\[
\E\|\epsbar_t\|^2 \le \frac{32\omega K^2L^2D^2}{\alpha_{t_a}^2M} + \frac{4\omega K^2}{\alpha_{t_a}^2M}\Big(\frac{\sigt^2}{\alpha_{t_a}} + \sigma^2\Big) + \frac{\sigt^2}{\alpha_t M},
\]
where $t_a$ is the last anchor round up to $t$.
\end{theorem}

\paragraph{Interpretation.} Unlike Theorem~\ref{thm:error}, this bound involves neither $\nabla f(x_t)$ nor $\xi$, so it holds without Assumptions \eqref{eq:interior} and \eqref{eq:het}. The last term is the statistical error of Theorem~\ref{thm:error}. The first two terms are the compression error, and they decay as $K^2/t_a^2$: the factor $K^2$ is the price of the anchor's age, and the factor $1/t_a^2$ is the reward of a slowly changing estimator. Since $1/t^2$ decays faster than the statistical error $\sigt^2/(Mt)$, the compression error is eventually negligible, for any $\omega$ and any degree of heterogeneity.

\emph{Proof sketch.} As in Theorem~\ref{thm:error}, the error splits orthogonally into a compression part, at most $\frac{\omega}{M^2}\sum_m\E\|d_{t,m}-d_{t_a,m}\|^2$, and the statistical part $\sigt^2/(M\alpha_t)$. The difference telescopes into at most $K$ increments
\[
d_{\tau+1,m}-d_{\tau,m} = \big(g_{\tau+1,m}-\tilde g_{\tau,m}\big) - \beta_{\tau+1}\big(d_{\tau,m}-\tilde g_{\tau,m}\big).
\]
The first part is at most $L\|x_{\tau+1}-x_\tau\|=O(LD/\tau)$ by smoothness and Lemma~\ref{lem:xdiff}. The second is $\beta_{\tau+1}=O(1/\tau)$ times a vector of second moment $O(\sigma^2+\sigt^2/\tau)$. Neither involves $\nabla f_m$ itself, which is why $\xi$ disappears. Cauchy--Schwarz over the at most $K$ increments gives the factor $K^2$ (Appendix~\ref{app:anchor}).

\begin{theorem}[Anchored Compressed $\mutwo$-SGD guarantee]\label{thm:anchorconv}
Let $f$ be convex, let assumptions \eqref{eq:domain} to \eqref{eq:smoothvar} hold for every $f_m$, and let Assumption \eqref{eq:interior} hold. Let $\alpha_t = t+1$, $\beta_1=1$ and $\beta_t = 1/\alpha_t$ for $t\ge2$. Define $A := 64L^2D^2 + 8\sigt^2 + 8\sigma^2$ and $B := 256L^2D^2 + \frac{32\sigt^2}{K} + 32\sigma^2$, and set
\[
\eta = \min\Big\{\frac{1}{8TL},\ \frac{D}{K^{2.5}}\sqrt{\frac{M}{\omega A}},\ \frac{D}{K}\sqrt{\frac{M}{\omega TB}},\ \frac{D}{\sigt T}\sqrt{\frac{M}{2}}\Big\}.
\]
Then Algorithm~\ref{alg:anchor} guarantees
\[
\E[f(x_T) - f(x^*)] \le \frac{16D^2L}{T} + \frac{4DK^{2.5}\sqrt{\omega A}}{T^2\sqrt{M}} + \frac{4DK\sqrt{\omega B}}{T^{1.5}\sqrt{M}} + \frac{3\sqrt{2}D\sigt}{T\sqrt{M}} + \frac{8D\sigt}{\sqrt{MT}}.
\]
\end{theorem}

\paragraph{Interpretation.} The leading term $\frac{8D\sigt}{\sqrt{MT}}$ is free of both $\omega$ and $\xi$, and coincides with the homogeneous one. Compression enters only through terms of order $T^{-1.5}$ and $T^{-2}$, at the cost of a polynomial dependence on $K$. The heterogeneity does not enter at all, and no bound on it is assumed. The term of order $T^{-2}$ is the cost of the first window, in which the anchor is the very first, and noisiest, estimator. The two compression terms are dominated by the leading term as long as $K\sqrt{\omega B}\le 2\sigt T$ and $K^{2.5}\sqrt{\omega A}\le 2\sigt T^{1.5}$, where $T=N/M$ is the number of samples per machine.

In terms of communication, a $1/K$ fraction of the rounds is sent at full precision, and each remaining round costs about a $1/(1+\omega)$ fraction of a full message (for Rand-$k$). Balancing the two by taking $K\asymp 1+\omega$ reduces the uplink by a factor of order $K$, and both conditions above then hold for $K\asymp\omega$ up to order $\sqrt{N/M}$, up to problem-dependent constants. Anchored compression therefore buys robustness to arbitrary heterogeneity, at a smaller admissible compression level than in the homogeneous case.

\emph{Proof sketch.} The template of Theorem~\ref{thm:conv} applies verbatim. The compression noise of round $t$ is fresh and has zero mean given $w_t$, the anchors and the local estimators, so it again drops out of the linear term (Lemma~\ref{lem:anchorunbiased}), which yields the same leading term. The only change is in $\eta\sum_t\alpha_t^2\E\|\epsbar_t\|^2$, where Theorem~\ref{thm:anchorerror} replaces Theorem~\ref{thm:error}, and since no $\|\nabla f\|^2$ term is created by compression, the step-size condition $\eta\le\frac{1}{8TL}$ does not involve $\omega$. Because $\alpha_t/\alpha_{t_a}\le 2$ outside the first window, the weighted sums of $K^2/\alpha_{t_a}^2$ are at most $K^2(K^3+4T)$ (Lemma~\ref{lem:window}), where the $K^3$ comes from the first window. The proof is in Appendix~\ref{app:anchor}.

In the homogeneous case Algorithm~\ref{alg:cmu2} already attains an $\omega$-free leading term without full-precision rounds, so Algorithm~\ref{alg:anchor} is intended for heterogeneous data.

\section{Experiments}

We evaluate Compressed $\mutwo$-SGD in two settings. In the convex setting (Section~\ref{sec:convex}) we test whether the behavior predicted by Theorem~\ref{thm:conv} is supported empirically. In the non-convex setting (Section~\ref{sec:nonconvex}) we train deep networks on CIFAR-10 and Tiny ImageNet. Experiments on heterogeneous data, comparing Algorithm~\ref{alg:cmu2} with anchored compression, are summarized in Section~\ref{sec:hetexp} and detailed in Appendix~\ref{app:het}. In the main experiments the $M$ workers sample i.i.d.\ from a common distribution. Each worker compresses its uplink message before transmission, while server-to-worker broadcasts remain at full precision. For unbiased compression we use Rand-$k$, which keeps a fraction $\rho = k/d$ of the coordinates and has $\omega = 1/\rho - 1$, and stochastic quantization (QSGD) with $s$ levels: each coordinate's normalized magnitude is stochastically rounded to one of the $s+1$ levels $\{0, 1/s, \dots, 1\}$, so that together with the sign it takes one of $2s+1$ values. We compare Compressed $\mutwo$-SGD, denoted C($\mutwo$), against compressed SGD, denoted C(SGD), and report uncompressed $\mutwo$-SGD and SGD as references. All results are averaged over three seeds. All methods are compared at an equal number of rounds. Note that $\mutwo$-SGD evaluates two gradients per sample (Section~\ref{sec:blocks}), which doubles the gradient computation but does not affect communication, the resource studied here.

\paragraph{Communication accounting.}
We report cumulative uplink communication, defined as the total number of bits transmitted from all $M$ workers to the server across all rounds. For Rand-$k$ we charge 32 bits per retained value plus $\lceil\log_2 d\rceil$ bits per index, where $d$ is the number of model parameters. For stochastic quantization with $s$ levels we charge $\lceil\log_2(2s+1)\rceil$ bits per coordinate plus a 32-bit scalar for the norm. Uncompressed methods are charged 32 bits per coordinate. Server-to-worker broadcasts are full-precision across all methods and are therefore excluded from the comparison. Under this accounting, a Rand-$k$ message costs a fraction $\rho\,(32+\lceil\log_2 d\rceil)/32$ of an uncompressed one: for ResNet-18 ($d\approx 11.2$M, $24$-bit indices), Rand-$5\%$ and Rand-$1\%$ reduce the uplink by about $11\times$ and $57\times$, and for logistic regression on MNIST ($d=7850$, $13$-bit indices), Rand-$0.5\%$ reduces it by about $140\times$.

\subsection{Convex Setting: Logistic Regression on MNIST}\label{sec:convex}

We train a logistic regression model on MNIST \citep{lecun2010mnist} with $M=4$ workers and the parameter schedule prescribed by the $\mutwo$ analysis \citep{dahan2025do}, $\alpha_t = t+1$ and $\beta_t = \frac{1}{t+1}$ (with $\beta_1=1$), using a per-worker batch size of 32. We tune the learning rate separately for each method at each compression level, selecting the value that yields the highest final test accuracy (Appendix~\ref{app:details}).

\begin{figure}[t]
\centering
\includegraphics[width=0.48\linewidth]{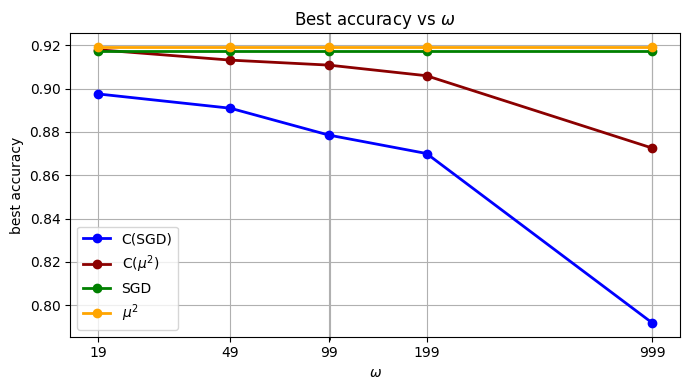}\hfill
\includegraphics[width=0.48\linewidth]{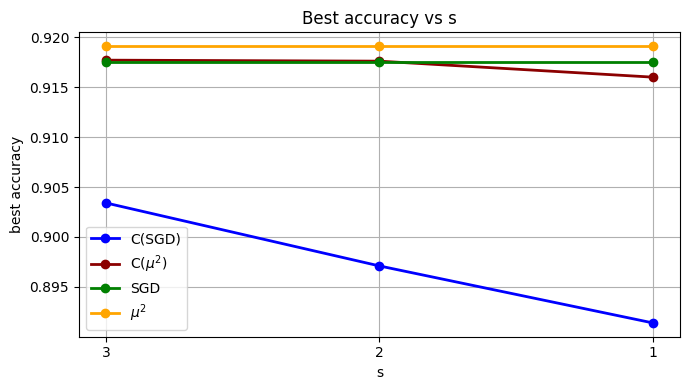}
\caption{Convex setting (MNIST logistic regression, $M=4$). Final test accuracy versus the compression level: Rand-$k$ as a function of $\omega=1/\rho-1$ (left) and QSGD as a function of the number of levels $s$ (right, where fewer levels mean stronger compression). Uncompressed $\mutwo$-SGD and SGD define a ceiling that is flat in $\omega$. Compressed $\mutwo$-SGD remains close to it across the range, while compressed SGD falls away as compression sharpens. Curves are averaged over three seeds.}
\label{fig:omega}
\end{figure}

\paragraph{Compression is confined to lower-order terms.}
Figure~\ref{fig:omega} reports the final test accuracy as a function of the compression level. The uncompressed methods are shown as horizontal references and define a ceiling of about $91.9\%$. Compressed $\mutwo$-SGD remains close to this ceiling across the range, losing about $0.5$, $0.8$ and $1.3$ points at $\omega=49$, $99$ and $199$ and departing substantially only at the most aggressive compression, while compressed SGD falls away from it steadily and increasingly quickly. Already at $\omega=19$ (Rand-$5\%$) compressed SGD is two points below the ceiling, whereas Compressed $\mutwo$-SGD matches it. The gap then widens as $\omega$ grows: at $\omega=199$ (Rand-$0.5\%$) the two methods reach about $90.6\%$ and $87.0\%$, and at $\omega=999$ (Rand-$0.1\%$) about $87.3\%$ and $79.2\%$. With QSGD, Compressed $\mutwo$-SGD stays within $0.3$ points of the ceiling even at $s=1$, whereas compressed SGD loses close to $3$ points. This is the behavior predicted by Theorem~\ref{thm:conv}: $\omega$ enters only the lower-order terms of the bound, so the accuracy is largely insensitive to the compression level until $\omega$ becomes comparable to the horizon, whereas for compressed SGD $\omega$ inflates the dominant term and the penalty grows accordingly. Indeed, these runs are short, about $470$ rounds, so $\omega=999$ exceeds $T$, outside the range $\omega\lesssim T$ in which the theory predicts that compression is invisible. This is where Compressed $\mutwo$-SGD starts to depart from the ceiling. The same pattern holds for both compressor families.

\begin{figure}[t]
\centering
\includegraphics[width=0.85\linewidth]{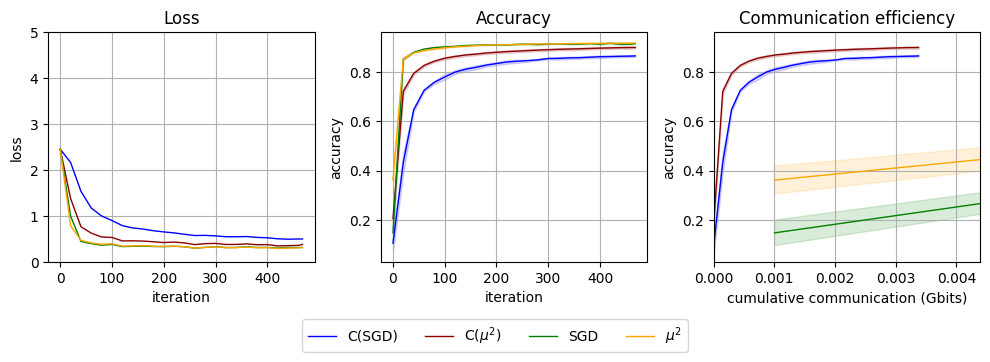}
\caption{Convex setting (MNIST, $M=4$), Rand-$k$ at $0.5\%$. Training loss versus iteration (left), test accuracy versus iteration (middle) and versus cumulative uplink communication in Gbit (right). Compressed $\mutwo$-SGD tracks the uncompressed methods per iteration and reaches near-ceiling accuracy at a small fraction of the communication cost. Curves are averaged over three seeds.}
\label{fig:mnist}
\end{figure}

\paragraph{Convergence and communication.}
Figure~\ref{fig:mnist} shows the underlying trajectories at Rand-$0.5\%$ ($\omega=199$), as a function of both training iteration and cumulative communication. Per iteration, Compressed $\mutwo$-SGD lags behind the uncompressed methods during the first rounds and then approaches them, ending about $1.5$ points below, while compressed SGD trails throughout. On the communication axis the difference is large: the entire training run of Compressed $\mutwo$-SGD, which ends at about $90\%$ accuracy, consumes about $0.0034$ Gbit of uplink, less than the cost of four uncompressed rounds ($0.001$ Gbit each). The communication advantage is most pronounced at aggressive compression, while at mild compression, where fewer bits are saved, the uncompressed methods eventually catch up in total communication. Results for the remaining compression levels are deferred to Appendix~\ref{app:mnist}.

\subsection{Non-Convex Setting: ResNet-18 on CIFAR-10 and Tiny ImageNet}\label{sec:nonconvex}

We train a ResNet-18 \citep{he2016deep} on CIFAR-10 \citep{krizhevsky2009learning} and on Tiny ImageNet \citep{le2015tiny} for 150 epochs, with $M=4$ workers and per-worker batch size 32 on CIFAR-10 and 64 on Tiny ImageNet, using Rand-$k$ at $5\%$ and $1\%$. Although our analysis covers convex objectives only, we follow common practice for methods analyzed in the convex setting (such as Adam \citep{kingma2014adam}) and use it as guidance, departing from it in two ways. First, instead of the decaying schedule of Section~\ref{sec:convex} we use $\alpha_t = \sqrt{t}$ and $\beta_t = \frac{1}{\alpha_t}$, and we floor both momentum parameters: the averaging weight $\alpha_t/\alpha_{1:t}$ is kept above $3\cdot 10^{-4}$ and $\beta_t$ above $0.05$ (Appendix~\ref{app:details}). The schedule therefore decays early in training and becomes constant momentum later, interpolating between the convex schedule and the constant momentum used by \citet{dahan2025do} in their non-convex experiments. The floors bound how far back each average reaches, so that neither the query point nor the estimator is dominated by early iterates from distant regions of the non-convex landscape. Second, all methods apply an Adam update to the aggregated estimator in place of the projected step on $w_t$. Since the $\mutwo$ estimator already carries momentum, we disable Adam's first moment ($\beta_1^{\mathrm{Adam}} = 0$) for Compressed $\mutwo$-SGD and keep $\beta_1^{\mathrm{Adam}} = 0.9$ for compressed SGD, so the two methods differ in the estimator being compressed and in where momentum is applied: before compression for C($\mutwo$), after aggregation for C(SGD). Learning rates are tuned separately for each method and compression level (Appendix~\ref{app:details}).

\begin{table}[t]
\caption{Final test accuracy (in percentages, mean $\pm$ std over three seeds) on CIFAR-10 and Tiny ImageNet with ResNet-18 and $M=4$ workers, for compressed SGD (C(SGD)) and Compressed $\mutwo$-SGD (C($\mutwo$)) under Rand-$k$. The first row reports the uncompressed methods. Parentheses give the drop relative to the method's own uncompressed accuracy. Under compression, the better result per dataset is in bold. C($\mutwo$) stays close to the uncompressed accuracy, while its advantage over C(SGD) widens as compression becomes more aggressive.}
\label{tab:nonconvex}
\centering
\small
\setlength{\tabcolsep}{3pt}
\resizebox{\linewidth}{!}{%
\begin{tabular}{lccccc}
\toprule
 & & \multicolumn{2}{c}{CIFAR-10} & \multicolumn{2}{c}{Tiny ImageNet} \\
\cmidrule(lr){3-4}\cmidrule(lr){5-6}
Compressor & $\omega$ & C(SGD) & C($\mutwo$) & C(SGD) & C($\mutwo$) \\
\midrule
Uncompressed & 0 & $92.95 \pm 0.06$ & $93.13 \pm 0.08$ & $57.23 \pm 0.07$ & $57.03 \pm 0.59$ \\
\midrule
Rand-5\% & 19 & $90.84 \pm 0.43$ \scriptsize{($-2.1$)} & $\mathbf{92.75 \pm 0.20}$ \scriptsize{($-0.4$)} & $54.73 \pm 0.13$ \scriptsize{($-2.5$)} & $\mathbf{55.37 \pm 0.34}$ \scriptsize{($-1.7$)} \\
Rand-1\% & 99 & $87.69 \pm 0.15$ \scriptsize{($-5.3$)} & $\mathbf{91.93 \pm 0.17}$ \scriptsize{($-1.2$)} & $50.85 \pm 0.44$ \scriptsize{($-6.4$)} & $\mathbf{54.55 \pm 0.38}$ \scriptsize{($-2.5$)} \\
\bottomrule
\end{tabular}}
\end{table}

\paragraph{Results.} Table~\ref{tab:nonconvex} reports the final test accuracy. Without compression the two methods perform similarly (within $0.2$ points), so the differences under compression reflect how well each method tolerates the compression noise. Compressed $\mutwo$-SGD stays close to its uncompressed accuracy at both compression levels, while compressed SGD degrades, and the gap between them widens as compression becomes more aggressive. At Rand-$1\%$, compressed SGD loses $5.3$ points on CIFAR-10 and $6.4$ points on Tiny ImageNet, whereas Compressed $\mutwo$-SGD loses $1.2$ and $2.5$ points: compressing the estimator removes between $60\%$ and $80\%$ of the accuracy cost of compression. On Tiny ImageNet, the harder task, Compressed $\mutwo$-SGD retains $54.6\%$ accuracy at Rand-$1\%$, against $50.9\%$ for compressed SGD. At Rand-$5\%$ the two methods are closer there ($55.4\%$ against $54.7\%$).

The training curves (Appendix~\ref{app:extra}, Figures~\ref{fig:cifar} and~\ref{fig:tiny}) show the same effect from the communication side. At Rand-$1\%$ on CIFAR-10, the entire 150-epoch run of Compressed $\mutwo$-SGD uses about $1.4$ Tbit of uplink, the cost of about $2.5$ uncompressed epochs, by which point the uncompressed methods are still below $70\%$ accuracy. The qualitative behavior predicted by the convex theory is thus also observed for deep networks, although with a schedule and an update rule that the theory does not cover.

\subsection{Heterogeneous Data}\label{sec:hetexp}

We partition CIFAR-10 across $M=16$ workers using a Dirichlet distribution with concentration parameter $0.1$ \citep{hsu2019measuring}, so that each worker holds samples from only a few classes, and compare Algorithm~\ref{alg:cmu2} with anchored compression under Rand-$k$ at $5\%$, $2\%$ and $0.5\%$ (Figure~\ref{fig:het} in Appendix~\ref{app:het}). In practice we run the gamma-projection variant of Algorithm~\ref{alg:anchor} (Algorithm~\ref{alg:gamma} in Appendix~\ref{app:gamma}). In a non-anchor round, each worker compresses only the part of its estimator that is orthogonal to its anchor and sends one extra scalar. This variant has the same guarantee as Algorithm~\ref{alg:anchor}, but the server must store the anchor of every worker rather than only their average. The projection protects against a stale anchor. With a long anchor period the estimator can drift far from its anchor, and the plain difference, and with it the compression noise, can become as large as the estimator itself. Removing the component along the anchor keeps the compressed vector no longer than either the difference or the estimator. The anchor period grows as compression becomes more aggressive ($K=121$, $302$ and $1205$), so that the full-precision anchor rounds account for roughly a tenth of the uplink budget. Anchoring improves the final test accuracy at every compression level: from about $84.5\%$ to $87.5\%$ at Rand-$5\%$, from about $81.5\%$ to $86\%$ at Rand-$2\%$, and from about $70\%$ to $81\%$ at Rand-$0.5\%$. It also remains ahead when accuracy is plotted against cumulative communication, which includes the anchor rounds. The gain grows as compression becomes more aggressive, in line with the qualitative message of the theory: the leading term of \eqref{eq:hetconv} grows as $\sqrt{\omega}\,\xi$, whereas that of Theorem~\ref{thm:anchorconv} is free of both. We stress that this is a non-convex experiment with a large anchor period, outside the regime covered by Theorem~\ref{thm:anchorconv}.

\section{Conclusion}\label{sec:conclusion}

We proposed Compressed $\mutwo$-SGD, which compresses each worker's $\mutwo$-SGD estimator instead of its stochastic gradient. Because the norm of this estimator shrinks during training, so does the compression noise. For convex objectives in the homogeneous setting, the compression parameter $\omega$ then affects only lower-order terms, and the method retains the leading-order rate of uncompressed distributed SGD while allowing, simultaneously, $\omega=\Theta(\sqrt{N})$ and $M=\Theta(\sqrt{N})$. In this regime compression is no longer a trade between bits and rounds, but a genuine saving in total communication. We extended the method to heterogeneous data through anchored compression, which compresses only the slowly changing part of each local estimator. Experiments on MNIST, CIFAR-10 and Tiny ImageNet support these findings, with the advantage over compressed SGD growing as compression becomes more aggressive.

\section{Acknowledgments}
The authors acknowledge support from the Israel Science Foundation (grant No. 3109/24).
This work was also partially supported by the Israel PBC-VATAT Moonshot Grant.

\bibliographystyle{unsrtnat}
\bibliography{refs}

\newpage
\appendix

\section{Lemmas}

\paragraph{Notation.} Throughout the appendix, $\Delta_t := f(x_t)-f(x^*)$, $\alpha_{1:t} := \sum_{\tau=1}^t\alpha_\tau$, $\epsilon_{t,m} := d_{t,m}-\nabla f_m(x_t)$ and $\epsbar_t := \dbar_t-\nabla f(x_t)$. In the homogeneous setting, $f_m\equiv f$. We let $\F_t$ be the $\sigma$-algebra generated by all samples $\{z_{\tau,m}\}$ and all compression randomness of rounds $\tau\le t$. Then $x_{t+1}$, $w_{t+1}$ and $d_{t,m}$ are $\F_t$-measurable, the round-$(t+1)$ samples are independent of $\F_t$, and the round-$t$ compression randomness is independent of $\F_{t-1}$ and of the round-$t$ samples.

\begin{lemma}[Self-bounding property \citep{levy2018online}]\label{lem:selfbound}
Let $f:\R^d\to\R$ be $L$-smooth with global minimizer $x^*$. Then for each $x\in\R^d$
\[
\|\nabla f(x)\|^2 \le 2L(f(x) - f(x^*)).
\]
\end{lemma}

\begin{lemma}[Restated from \citet{dahan2025do}]\label{lem:seq}
Let $\{A_t\}_{t=1}^T$ be a sequence of nonnegative real numbers, and suppose $B\in\R$ is such that, for every $t\in\{1,\dots,T\}$,
\[
A_t \;\le\; B + \frac{1}{2T}\sum_{\tau=1}^{T}A_\tau.
\]
Then
\[
A_T \;\le\; 2B.
\]
\end{lemma}
\begin{proof}
Summing over $t$ gives $\sum_{t}A_t\le TB+\frac12\sum_t A_t$, so $\frac{1}{2T}\sum_t A_t\le B$, and the claim follows from the assumption with $t=T$.
\end{proof}

\begin{lemma}[Unbiased compression]\label{lem:unbiased}
Let $C$ be an unbiased compressor whose randomness at round $\tau$ is drawn independently of all quantities computed before the round-$\tau$ compression, in particular of $x_\tau$, $w_\tau$ and $d_{\tau,1},\dots,d_{\tau,M}$. Then
\[
\E\Big\langle\nabla f(x_\tau) - \frac{1}{M}\sum_{m=1}^{M}C(d_{\tau,m}),\ w_\tau - x^*\Big\rangle
= \E\Big\langle\nabla f(x_\tau) - \frac{1}{M}\sum_{m=1}^{M}d_{\tau,m},\ w_\tau - x^*\Big\rangle .
\]
\end{lemma}
\begin{proof}
By the law of total expectation, we condition on $x_\tau$, $w_\tau$ and $d_{\tau,1},\dots,d_{\tau,M}$. Given these, $\nabla f(x_\tau)$ and $w_\tau - x^*$ are fixed ($x_\tau,w_\tau$ are $\F_{\tau-1}$-measurable) and the only remaining randomness is that of the compressor, which is independent of them. Since $C$ is unbiased,
\[
\E\big[C(d_{\tau,m}) \mid x_\tau, w_\tau, d_{\tau,1},\dots,d_{\tau,M}\big] = d_{\tau,m},
\]
and by linearity of the inner product,
\[
\begin{aligned}
&\E\Big[\Big\langle\nabla f(x_\tau) - \frac{1}{M}\sum_{m=1}^{M}C(d_{\tau,m}),\ w_\tau - x^*\Big\rangle \,\Big|\, x_\tau, w_\tau, d_{\tau,1},\dots,d_{\tau,M}\Big]\\
&\qquad= \Big\langle\nabla f(x_\tau) - \frac{1}{M}\sum_{m=1}^{M}d_{\tau,m},\ w_\tau - x^*\Big\rangle .
\end{aligned}
\]
Taking expectation on both sides completes the proof.
\end{proof}

\begin{lemma}\label{lem:anchorunbiased}
Let $C$ be an unbiased compressor and let $\dbar_\tau$ be the aggregate formed by the server at round $\tau$ of Algorithm~\ref{alg:anchor}. Then
\[
\E\big\langle\nabla f(x_\tau) - \dbar_\tau,\ w_\tau - x^*\big\rangle = \E\Big\langle\nabla f(x_\tau) - \frac{1}{M}\sum_{m=1}^{M}d_{\tau,m},\ w_\tau - x^*\Big\rangle .
\]
\end{lemma}
\begin{proof}
In an anchor round $\dbar_\tau=\frac1M\sum_m d_{\tau,m}$ exactly. Otherwise, with $t_a$ the last anchor round before $\tau$, $\dbar_\tau=\frac1M\sum_m\big(d_{t_a,m}+C(d_{\tau,m}-d_{t_a,m})\big)$, and the proof follows that of Lemma~\ref{lem:unbiased} with additional conditioning on the anchors $d_{t_a,1},\dots,d_{t_a,M}$, which gives $\E[\dbar_\tau\mid\cdot\,]=\frac1M\sum_m d_{\tau,m}$.
\end{proof}

\begin{lemma}[$\mutwo$-SGD error, cf.\ \citet{dahan2025do}, Theorem 4.1]\label{lem:mu2}
Let $\K$ be convex, let assumptions \eqref{eq:domain}, \eqref{eq:variance}, \eqref{eq:smooth} and \eqref{eq:smoothvar} hold, and let $d_t$ be the STORM estimator of Section~\ref{sec:blocks}, queried at Anytime averages $x_t$ of points $w_t\in\K$ that are $\F_{t-1}$-measurable, with $\alpha_t = t+1$, $\beta_1=1$ and $\beta_t = \frac{1}{\alpha_t}$ for $t\ge2$. Then for every $t\ge1$
\[
\E\|\epsilon_t\|^2 = \E\|d_t - \nabla f(x_t)\|^2 \le \frac{\sigt^2}{\alpha_t},\qquad\text{where }\ \sigt^2 = 32D^2\sigma_L^2 + 2\sigma^2.
\]
\end{lemma}
\begin{proof}
For $t=1$, $\beta_1=1$ gives $d_1=g_1$, so $\E\|\epsilon_1\|^2\le\sigma^2\le\sigt^2/2=\sigt^2/\alpha_1$.\footnote{The initialization matters: with $\beta_1=1/\alpha_1=1/2$ and $d_0=0$, one would get $d_1=g_1/2$, a biased estimator whose error does not satisfy this bound.} For $t\ge2$, as in Section~\ref{sec:blocks}, $\epsilon_t=(1-\beta_t)\epsilon_{t-1}+\zeta_t$, where $\zeta_t=\beta_t(g_t-\nabla f(x_t))+(1-\beta_t)Z_t$ and $Z_t=(g_t-\tilde g_{t-1})-(\nabla f(x_t)-\nabla f(x_{t-1}))$. Since $x_t,x_{t-1},\epsilon_{t-1}$ are $\F_{t-1}$-measurable and $z_t$ is fresh, $\E[\zeta_t\mid\F_{t-1}]=0$, hence
\[
\E\|\epsilon_t\|^2=(1-\beta_t)^2\E\|\epsilon_{t-1}\|^2+\E\|\zeta_t\|^2 .
\]
By assumptions \eqref{eq:variance} and \eqref{eq:smoothvar} and Lemma~\ref{lem:xdiff}, and since $1-\beta_t=\alpha_{t-1}/\alpha_t$,
\[
\E\|\zeta_t\|^2\le 2\beta_t^2\sigma^2+2(1-\beta_t)^2\sigma_L^2\,\E\|x_t-x_{t-1}\|^2\le\frac{2\sigma^2}{\alpha_t^2}+\frac{2\alpha_{t-1}^2}{\alpha_t^2}\cdot\frac{16D^2\sigma_L^2}{\alpha_{t-1}^2}=\frac{\sigt^2}{\alpha_t^2}.
\]
Multiplying by $\alpha_t^2$ gives $\alpha_t^2\E\|\epsilon_t\|^2\le\alpha_{t-1}^2\E\|\epsilon_{t-1}\|^2+\sigt^2$, and by induction $\alpha_t^2\E\|\epsilon_t\|^2\le\alpha_{t-1}\sigt^2+\sigt^2=\alpha_t\sigt^2$.
\end{proof}

\begin{lemma}\label{lem:local}
Let assumptions \eqref{eq:domain}, \eqref{eq:variance}, \eqref{eq:smooth} and \eqref{eq:smoothvar} hold for each worker $m = 1,\dots,M$, and let $\alpha_t = t+1$, $\beta_1=1$ and $\beta_t = 1/\alpha_t$ for $t\ge2$. Let $x_t$ be the query points of Algorithm~\ref{alg:cmu2} or~\ref{alg:anchor}. Then for every $m\in[M]$ and $t\ge1$
\[
\E\|\epsilon_{t,m}\|^2 = \E\|d_{t,m} - \nabla f_m(x_t)\|^2 \le \frac{\sigt^2}{\alpha_t}.
\]
\end{lemma}
\begin{proof}
Each worker runs its own STORM estimator of $\nabla f_m$, on its own exact past estimates (compression is applied only to the transmitted message). The query points are Anytime averages of points $w_t\in\K$ that are $\F_{t-1}$-measurable, and each worker's sample $z_{t,m}$ is independent of $\F_{t-1}$, which contains the past samples, query points and compression noise of all workers. These are the conditions of Lemma~\ref{lem:mu2}.
\end{proof}

\begin{lemma}\label{lem:cross}
For every $t\ge 1$ and $m\ne n$,
\[
\E\langle\epsilon_{t,m}, \epsilon_{t,n}\rangle = 0 .
\]
Consequently,
\[
\E\norm{\frac{1}{M}\sum_{m=1}^M \big(d_{t,m} - \nabla f_m(x_t)\big)}^2 = \frac{1}{M^2}\sum_{m=1}^{M}\E\|d_{t,m} - \nabla f_m(x_t)\|^2 \le \frac{\sigt^2}{M\alpha_t}.
\]
\end{lemma}
\begin{proof}
Recall that $x_t$, $x_{t-1}$ and $\epsilon_{t-1,m}$ are $\F_{t-1}$-measurable. By the update rule of $d_{t,m}$,
\[
\epsilon_{t,m} = (1-\beta_t)\,\epsilon_{t-1,m} + \bigl(g_{t,m} - \nabla f_m(x_t)\bigr) - (1-\beta_t)\bigl(\tilde g_{t-1,m} - \nabla f_m(x_{t-1})\bigr),
\]
where the last two terms depend on $\F_{t-1}$ and on the fresh sample $z_{t,m}$, and have zero mean given $\F_{t-1}$. Hence $\E[\epsilon_{t,m}\mid\F_{t-1}] = (1-\beta_t)\,\epsilon_{t-1,m}$. Since $z_{t,m}$ and $z_{t,n}$ are independent, $\epsilon_{t,m}$ and $\epsilon_{t,n}$ are conditionally independent given $\F_{t-1}$, and therefore
\[
\E\bigl[\langle\epsilon_{t,m},\epsilon_{t,n}\rangle \mid \F_{t-1}\bigr] = \bigl\langle\E[\epsilon_{t,m}\mid\F_{t-1}], \E[\epsilon_{t,n}\mid\F_{t-1}]\bigr\rangle = (1-\beta_t)^2\langle\epsilon_{t-1,m},\epsilon_{t-1,n}\rangle.
\]
Taking expectations, $\E\langle\epsilon_{t,m},\epsilon_{t,n}\rangle = (1-\beta_t)^2\,\E\langle\epsilon_{t-1,m},\epsilon_{t-1,n}\rangle$. For $t=1$, since $\beta_1=1$, $\epsilon_{1,m} = g_{1,m} - \nabla f_m(x_1)$ and $\epsilon_{1,n}$ are independent with zero mean, so their cross term is zero, and the first claim follows by induction. The second claim follows by expanding the square and applying Lemma~\ref{lem:local}.
\end{proof}

\begin{lemma}\label{lem:alpha}
Let $\alpha_t = t+1$. Then $\alpha_t^2 \le 2\alpha_{1:t}$ for every $t\ge1$.
\end{lemma}
\begin{proof}
For $t\ge 1$,
$
\alpha_{1:t}=\sum_{\tau=1}^{t}(\tau + 1) = \frac{(t+3)t}{2} \ge \frac{(t+1)^2}{2} = \frac{\alpha_t^2}{2}
$,
since $t^2+3t\ge t^2+2t+1$.
\end{proof}

\begin{lemma}\label{lem:xdiff}
Let $\alpha_t = t+1$ and let the query points follow the Anytime update
\[
x_t = \frac{\alpha_{1:t-1}}{\alpha_{1:t}}\,x_{t-1} + \frac{\alpha_t}{\alpha_{1:t}}\,w_t,
\]
with $x_1 = w_1$ and $w_t\in\K$ for all $t$. Then for every $t\ge 2$,
\[
\|x_t - x_{t-1}\|^2 \le \frac{16D^2}{t^2} = \frac{16D^2}{\alpha_{t-1}^2}.
\]
\end{lemma}
\begin{proof}
Multiplying the update by $\alpha_{1:t}$ and using $\alpha_{1:t} = \alpha_{1:t-1} + \alpha_t$ gives
$
\alpha_{1:t-1}x_t + \alpha_t x_t = \alpha_{1:t-1}x_{t-1} + \alpha_t w_t,
$
and dividing both sides by $\alpha_{1:t-1}$,
\[
x_t - x_{t-1} = \frac{\alpha_t}{\alpha_{1:t-1}}\,(w_t - x_t).
\]
For $\alpha_t = t+1$ and $t\ge 2$,
\[
\alpha_{1:t-1} = \sum_{\tau=1}^{t-1}(\tau+1) = \frac{(t-1)(t+2)}{2} \quad\Rightarrow\quad \frac{\alpha_t}{\alpha_{1:t-1}} = \frac{2(t+1)}{(t-1)(t+2)} \le \frac{4}{t},
\]
where the inequality is equivalent to $2t(t+1)\le 4(t-1)(t+2)$, that is $t^2 + t - 4\ge 0$, which holds for every $t\ge 2$. Moreover, $x_t$ is a convex combination of $w_1,\dots,w_t\in\K$, so $x_t\in\K$ and $\|w_t - x_t\|\le D$ by \eqref{eq:domain}. Combining,
\[
\|x_t - x_{t-1}\|^2 = \Big(\frac{\alpha_t}{\alpha_{1:t-1}}\Big)^2\|w_t - x_t\|^2 \le \frac{16D^2}{t^2} = \frac{16D^2}{\alpha_{t-1}^2},
\]
where the last equality uses $\alpha_{t-1} = t$.
\end{proof}

\section{Proofs for Section~\ref{sec:cmu2}}\label{app:proofs}

We prove the results directly in the heterogeneous setting of \eqref{eq:heterror}--\eqref{eq:hetconv}. Theorems~\ref{thm:error} and~\ref{thm:conv} are the special case $f_m\equiv f$, for which Assumption~\eqref{eq:het} holds with $\xi = 0$.

\subsection{Proof of Theorem~\ref{thm:error}}\label{app:thm31}

The proof follows the spirit of Theorem~4.1 of \citet{dahan2025do}, with modifications that accommodate the distributed compressed setting: the estimator $\dbar_t = \frac{1}{M}\sum_{m=1}^{M}C(d_{t,m})$ aggregates compressed local estimators of $M$ workers rather than a single worker's uncompressed estimator.

\begin{proof}
Since $\nabla f(x_t)=\frac1M\sum_m\nabla f_m(x_t)$,
\begin{align*}
\E\norm{\epsbar_t}^2 &= \E\norm{\frac{1}{M}\sum_{m=1}^{M}\big(C(d_{t,m}) - d_{t,m}\big) + \frac{1}{M}\sum_{m=1}^{M}\big(d_{t,m} - \nabla f_m(x_t)\big)}^2\\
&\underbrace{=}_{(1)} \E\norm{\frac{1}{M}\sum_{m=1}^{M}\big(C(d_{t,m}) - d_{t,m}\big)}^2 + \E\norm{\frac{1}{M}\sum_{m=1}^{M}\big(d_{t,m} - \nabla f_m(x_t)\big)}^2\\
&\underbrace{\le}_{(2)} \frac{1}{M^2}\sum_{m=1}^{M}\E\norm{C(d_{t,m}) - d_{t,m}}^2 + \frac{\sigt^2}{M\alpha_t}\\
&\underbrace{\le}_{(3)} \frac{\omega}{M^2}\sum_{m=1}^{M}\E\norm{\epsilon_{t,m} + \nabla f_m(x_t)}^2 + \frac{\sigt^2}{M\alpha_t}\\
&\underbrace{\le}_{(4)} \frac{2\omega}{M^2}\sum_{m=1}^{M}\E\norm{\epsilon_{t,m}}^2 + \frac{2\omega}{M^2}\sum_{m=1}^{M}\E\norm{\nabla f_m(x_t)}^2 + \frac{\sigt^2}{M\alpha_t}\\
&\underbrace{=}_{(5)} \frac{2\omega}{M^2}\sum_{m=1}^{M}\E\norm{\epsilon_{t,m}}^2 + \frac{2\omega}{M^2}\sum_{m=1}^{M}\E\norm{\nabla f_m(x_t) - \nabla f(x_t)}^2\\
&\qquad + \frac{2\omega}{M}\E\norm{\nabla f(x_t)}^2 + \frac{\sigt^2}{M\alpha_t}\\
&\underbrace{\le}_{(6)} \frac{\sigt^2(2\omega+1)}{M\alpha_t} + \frac{2\omega}{M}\xi^2 + \frac{2\omega}{M}\E\norm{\nabla f(x_t)}^2 .
\end{align*}
\end{proof}
Here (1) holds because, conditioned on $\F_{t-1}$ and the round-$t$ samples, the compression noises $C(d_{t,m})-d_{t,m}$ have zero mean, so the cross term vanishes. Step (2) uses that the compression noises are, in addition, independent across workers, together with Lemma~\ref{lem:cross}. Step (3) follows from the variance bound \eqref{eq:unbiased}, $\E[\norm{C(d_{t,m}) - d_{t,m}}^2\mid d_{t,m}] \le \omega\norm{d_{t,m}}^2$, and $d_{t,m}=\epsilon_{t,m}+\nabla f_m(x_t)$. Step (4) uses $\norm{a+b}^2 \le 2\norm{a}^2 + 2\norm{b}^2$. Step (5) expands $\nabla f_m=(\nabla f_m-\nabla f)+\nabla f$ and uses $\sum_m(\nabla f_m(x_t)-\nabla f(x_t))=0$, so that the cross term vanishes. Finally, (6) uses Lemma~\ref{lem:local} and the bounded heterogeneity \eqref{eq:het}.

The bound has three terms with distinct origins. The first decays as $1/t$ regardless of the compression strength, inheriting the shrinking-error property of $\mutwo$-SGD. The second is due to heterogeneity, and the third, scaled by the compression parameter $\omega$, is proportional to $\|\nabla f(x_t)\|^2$ and therefore vanishes as $x_t$ approaches the optimum $x^*$.

\subsection{Proof of Theorem~\ref{thm:conv}}\label{app:thm32}

We use two classical results. The first is the regret bound of projected online gradient descent (e.g.\ Theorem~15.1 of \citet{cutkosky2022ec525} and \citet{zinkevich2003online}).
\begin{theorem}\label{thm:ogd}
For any sequence of vectors $g_1,\dots,g_T$, the iterates $w_{t+1} = \Pi_\K(w_t - \eta g_t)$ with $w_1\in\K$ satisfy, for any $u\in\K$,
\[
\sum_{t=1}^{T}\langle g_t, w_t - u\rangle \le \frac{D^2}{2\eta} + \frac{\eta}{2}\sum_{t=1}^{T}\|g_t\|^2 .
\]
\end{theorem}
In our case $g_t = \alpha_t\dbar_t$ and $u = x^*$:
\begin{equation}\label{eq:ogd}
\sum_{t=1}^{T}\alpha_t\langle\dbar_t, w_t - x^*\rangle \le \frac{D^2}{2\eta} + \frac{\eta}{2}\sum_{t=1}^{T}\|\alpha_t\dbar_t\|^2 .
\end{equation}
The second is the Anytime guarantee (Theorem~1 of \citet{cutkosky2019anytime}).
\begin{theorem}\label{thm:anytime}
Let $\K$ be convex, let $f:\K\to\R$ be convex, let $\alpha_t> 0$, and let $x_t = \frac{\sum_{\tau=1}^t\alpha_\tau w_\tau}{\sum_{\tau=1}^t\alpha_\tau}$ for any sequence $w_1,\dots, w_t\in \K$. Then for any $u\in \K$,
\begin{equation}\label{eq:anytime}
\alpha_{1:t}(f(x_t) - f(u)) \le \sum_{\tau=1}^{t}\alpha_\tau\langle\nabla f(x_\tau), w_\tau - u\rangle .
\end{equation}
\end{theorem}

\begin{proof}[Proof of Theorem~\ref{thm:conv} and of \eqref{eq:hetconv}]
Fix $t\le T$. Combining \eqref{eq:anytime} with $u=x^*$ and \eqref{eq:ogd} (applied up to round $t$),
\begin{align*}
\alpha_{1:t}\Delta_t &\le \sum_{\tau=1}^{t}\alpha_\tau\langle\nabla f(x_\tau), w_\tau - x^*\rangle
= \sum_{\tau=1}^{t}\alpha_\tau\langle\dbar_\tau, w_\tau - x^*\rangle + \sum_{\tau=1}^{t}\alpha_\tau\langle\nabla f(x_\tau) - \dbar_\tau, w_\tau - x^*\rangle\\
&\le \frac{D^2}{2\eta} + \frac{\eta}{2}\sum_{\tau=1}^{t}\alpha_\tau^2\norm{\epsbar_\tau + \nabla f(x_\tau)}^2 + \sum_{\tau=1}^{t}\alpha_\tau\langle\nabla f(x_\tau) - \dbar_\tau, w_\tau - x^*\rangle\\
&\underbrace{\le}_{(1)} \frac{D^2}{2\eta} + \eta\sum_{\tau=1}^{t}\alpha_\tau^2\|\epsbar_\tau\|^2 + 2L\eta\sum_{\tau=1}^{t}\alpha_\tau^2\Delta_\tau\\
&\qquad + \sum_{\tau=1}^{t}\alpha_\tau\langle\nabla f(x_\tau) - \dbar_\tau, w_\tau - x^*\rangle ,
\end{align*}
where (1) uses $\norm{a+b}^2\le2\norm{a}^2+2\norm{b}^2$ and the self-bounding Lemma~\ref{lem:selfbound}. Taking expectations,
\begin{align*}
\E\,\alpha_{1:t}\Delta_t
&\underbrace{\le}_{(2)} \frac{D^2}{2\eta} + \eta\sum_{\tau=1}^{t}\alpha_\tau^2\E\|\epsbar_\tau\|^2 + 2L\eta\sum_{\tau=1}^{t}\alpha_\tau^2\E\Delta_\tau\\
&\qquad + D\sum_{\tau=1}^{t}\alpha_\tau\sqrt{\E\norm{\frac{1}{M}\sum_{m=1}^{M}\big(\nabla f_m(x_\tau) - d_{\tau,m}\big)}^2}\\
&\underbrace{\le}_{(3)} \frac{D^2}{2\eta} + \frac{\sigt^2(2\omega+1)}{M}\eta\sum_{\tau=1}^{t}\alpha_\tau + \frac{2\omega\xi^2}{M}\eta\sum_{\tau=1}^{t}\alpha_\tau^2 + 2L\eta\Big(1+\frac{2\omega}{M}\Big)\sum_{\tau=1}^{t}\alpha_\tau^2\E\Delta_\tau\\
&\qquad + \frac{D\sigt}{\sqrt{M}}\sum_{\tau=1}^{t}\sqrt{\alpha_\tau}\\
&\underbrace{\le}_{(4)} \frac{D^2}{2\eta} + \frac{\sigt^2(2\omega+1)}{M}\eta\sum_{\tau=1}^{T}\alpha_\tau + \frac{2\omega\xi^2}{M}\eta\sum_{\tau=1}^{T}\alpha_\tau^2 + 4L\eta\Big(1 + \frac{2\omega}{M}\Big)\sum_{\tau=1}^{T}\alpha_{1:\tau}\E\Delta_\tau\\
&\qquad + \frac{D\sigt}{\sqrt{M}}\sum_{\tau=1}^{T}\sqrt{\alpha_\tau},
\end{align*}
where (2) uses Lemma~\ref{lem:unbiased} to replace $\dbar_\tau$ by $\frac1M\sum_m d_{\tau,m}$ in the bias term, then Cauchy--Schwarz with $\|w_\tau-x^*\|\le D$ and Jensen's inequality $\E X\le\sqrt{\E X^2}$. Step (3) plugs in \eqref{eq:heterror}, i.e.\ Theorem~\ref{thm:error}, together with $\E\|\nabla f(x_\tau)\|^2\le2L\,\E\Delta_\tau$ (Lemma~\ref{lem:selfbound}), and bounds the bias term by Lemma~\ref{lem:cross}. Finally, (4) uses Lemma~\ref{lem:alpha} and extends all sums of nonnegative terms to $T$.

Assume that the step size satisfies $\eta\le\frac{1}{8TL\left(1+\frac{2\omega}{M}\right)}$. Then $4L\eta(1+2\omega/M)\le\frac{1}{2T}$, and
\[
\E\,\alpha_{1:t}\Delta_t \le B + \frac{1}{2T}\sum_{\tau=1}^{T}\E\,\alpha_{1:\tau}\Delta_\tau ,
\]
where
\[
B := \frac{D^2}{2\eta} + \frac{\sigt^2(2\omega+1)}{M}\eta\sum_{\tau=1}^T\alpha_\tau + \frac{2\omega\xi^2}{M}\eta\sum_{\tau=1}^T\alpha_\tau^2 + \frac{D\sigt}{\sqrt{M}}\sum_{\tau=1}^T\sqrt{\alpha_\tau} .
\]
Applying Lemma~\ref{lem:seq} with $A_t = \E[\alpha_{1:t}\Delta_t]$, and using $\sum_{\tau=1}^T\alpha_\tau = \alpha_{1:T}$, $\sum_{\tau=1}^T\alpha_\tau^2 \le 2\sum_{\tau=1}^T\alpha_{1:\tau} \le 2T\alpha_{1:T}$ (Lemma~\ref{lem:alpha}) and $\sum_{\tau=1}^T\sqrt{\alpha_\tau}\le T\sqrt{T+1}\le 2T^{3/2}$, gives
\begin{equation}\label{eq:final}
\E\,\alpha_{1:T}\Delta_T \le \frac{D^2}{\eta} + \frac{2\sigt^2(2\omega+1)}{M}\eta\,\alpha_{1:T} + \frac{8\omega\xi^2}{M}\eta\,T\alpha_{1:T} + \frac{4D\sigt}{\sqrt{M}}T^{3/2}.
\end{equation}
Dividing by $\alpha_{1:T}\ge T^2/2$,
\[
\E\Delta_T \le \frac{2D^2}{T^2\eta} + \frac{2\sigt^2(2\omega+1)}{M}\eta + \frac{8\omega\xi^2}{M}\eta T + \frac{8D\sigt}{\sqrt{TM}} .
\]
We choose
\[
\eta = \min\Big\{\frac{1}{24TL},\ \frac{M}{24TL\omega},\ \frac{D}{T\sigt}\sqrt{\frac{M}{2(2\omega+1)}},\ \frac{D}{2\xi}\sqrt{\frac{M}{\omega T^{3}}}\Big\},
\]
where the last entry is absent when $\xi=0$. The first two entries guarantee $8TL(1+2\omega/M)\eta\le\frac13+\frac23=1$, as assumed above. Bounding $\frac{1}{\eta}$ by the sum of the reciprocals of the four entries, and each remaining occurrence of $\eta$ by the corresponding entry,
\[
\frac{2D^2}{T^2\eta}\le\frac{48D^2L}{T}+\frac{48D^2L\omega}{TM}+\frac{2D\sigt\sqrt{2(2\omega+1)}}{T\sqrt{M}}+\frac{4D\sqrt{\omega}\,\xi}{\sqrt{TM}},
\]
\[
\frac{2\sigt^2(2\omega+1)}{M}\eta\le\frac{D\sigt\sqrt{2(2\omega+1)}}{T\sqrt{M}},\qquad \frac{8\omega\xi^2}{M}\eta T\le \frac{4D\sqrt{\omega}\,\xi}{\sqrt{TM}} .
\]
Plugging these back into the guarantee,
\[
\E\Delta_T \le \frac{48D^2L}{T} + \frac{48D^2L\omega}{TM} + \frac{3D\sigt\sqrt{2(2\omega+1)}}{T\sqrt{M}} + \frac{8D(\sigt + \sqrt{\omega}\xi)}{\sqrt{TM}} ,
\]
which is \eqref{eq:hetconv}. Setting $\xi=0$ gives Theorem~\ref{thm:conv}.
\end{proof}

\section{Proofs for Section~\ref{sec:het}: Anchored Compression}\label{app:anchor}

The proofs follow the general steps of Appendices~\ref{app:thm31} and~\ref{app:thm32}, where instead of compressing the estimator $d_{t,m}$ we compress the difference between the current estimator and the last anchor, and every $K$ rounds a new full-precision anchor is sent. Recall that in Algorithm~\ref{alg:anchor}, $\dbar_t = \dbar_{t_a} + \frac{1}{M}\sum_{m=1}^{M}C(d_{t,m} - d_{t_a,m})$ with $\dbar_{t_a}=\frac1M\sum_m d_{t_a,m}$, and $\epsbar_t = \dbar_t - \nabla f(x_t)$. Throughout, the anchor rounds are $\{1,K,2K,\dots\}$, so that $t-t_a\le K-1$.

\subsection{Proof of Theorem~\ref{thm:anchorerror}}

\begin{proof}
If $t=t_a$ is an anchor round, then $\epsbar_t=\frac1M\sum_m\epsilon_{t,m}$ and the claim follows from Lemma~\ref{lem:cross}. Otherwise,
\begin{align*}
\E\|\epsbar_t\|^2 &= \E\norm{\frac{1}{M}\sum_{m=1}^{M}\left(C(d_{t,m} - d_{t_a,m}) - (d_{t,m}-d_{t_a,m})\right) + \frac{1}{M}\sum_{m=1}^{M}\big(d_{t,m} - \nabla f_m(x_t)\big)}^2\\
&\underbrace{=}_{(1)} \frac{1}{M^2}\sum_{m=1}^{M}\E\norm{C(d_{t,m} - d_{t_a,m})-(d_{t,m} - d_{t_a,m})}^2\\
&\qquad + \E\norm{\frac{1}{M}\sum_{m=1}^{M}\big(d_{t,m} - \nabla f_m(x_t)\big)}^2\\
&\underbrace{\le}_{(2)} \frac{\omega}{M^2}\sum_{m=1}^{M}\E\|d_{t,m} - d_{t_a,m}\|^2 + \frac{\sigt^2}{\alpha_t M}\\
&\underbrace{=}_{(3)} \frac{\omega}{M^2}\sum_{m=1}^{M}\E\norm{\sum_{\tau=t_a}^{t-1}\big(d_{\tau+1,m} - d_{\tau,m}\big)}^2 + \frac{\sigt^2}{\alpha_t M}\\
&\underbrace{\le}_{(4)} \frac{\omega K}{M^2}\sum_{m=1}^{M}\sum_{\tau=t_a}^{t-1}\E\|d_{\tau+1,m} - d_{\tau,m}\|^2 + \frac{\sigt^2}{\alpha_t M}\\
&= \frac{\omega K}{M^2}\sum_{m=1}^{M}\sum_{\tau=t_a}^{t-1}\E\|g_{\tau+1,m} - \tilde g_{\tau,m} - \beta_{\tau+1}(d_{\tau,m} - \tilde g_{\tau,m})\|^2 + \frac{\sigt^2}{\alpha_t M}\\
&\underbrace{\le}_{(5)} \frac{2\omega K}{M^2}\sum_{m=1}^{M}\sum_{\tau=t_a}^{t-1}\Big(\E\|g_{\tau+1,m} - \tilde g_{\tau,m}\|^2 + \beta_{\tau+1}^2\E\|d_{\tau,m} - \tilde g_{\tau,m}\|^2\Big)\\
&\qquad + \frac{\sigt^2}{\alpha_t M}\\
&\underbrace{\le}_{(6)} \frac{2\omega K}{M^2}\sum_{m=1}^{M}\sum_{\tau=t_a}^{t-1}\Big(L^2\E\|x_{\tau+1} - x_\tau\|^2\\
&\qquad + 2\beta_{\tau+1}^2\big(\E\|\epsilon_{\tau,m}\|^2 + \E\|\nabla f_m(x_\tau) - \tilde g_{\tau,m}\|^2\big)\Big) + \frac{\sigt^2}{\alpha_t M}\\
&\underbrace{\le}_{(7)} \frac{32\omega KL^2D^2}{M}\sum_{\tau=t_a}^{t-1}\frac{1}{\alpha_\tau^2} + \frac{4\omega K}{M}\sum_{\tau=t_a}^{t-1}\beta_{\tau+1}^2\Big(\frac{\sigt^2}{\alpha_\tau} + \sigma^2\Big) + \frac{\sigt^2}{\alpha_t M}\\
&\underbrace{\le}_{(8)} \frac{32\omega K^2L^2D^2}{\alpha_{t_a}^2M} + \frac{4\omega K^2}{\alpha_{t_a}^2M}\Big(\frac{\sigt^2}{\alpha_{t_a}} + \sigma^2\Big) + \frac{\sigt^2}{\alpha_t M}.
\end{align*}
\end{proof}
Here (1) holds because, conditioned on $\F_{t-1}$, the round-$t$ samples and the anchors, the compression noises have zero mean and are independent across workers. Step (2) is \eqref{eq:unbiased} together with Lemma~\ref{lem:cross}. Step (3) is the telescoping sum $d_{t,m}-d_{t_a,m}=\sum_{\tau=t_a}^{t-1}(d_{\tau+1,m}-d_{\tau,m})$. Step (4) is Cauchy--Schwarz, $\norm{\sum_{\tau=t_a}^{t-1}a_\tau}^2 \le (t-t_a)\sum_{\tau=t_a}^{t-1}\|a_\tau\|^2$, with $t - t_a\le K$. The subsequent equality is the update rule $d_{\tau+1,m}=g_{\tau+1,m}+(1-\beta_{\tau+1})(d_{\tau,m}-\tilde g_{\tau,m})$. Steps (5) and (6) use $\norm{a+b}^2\le 2\norm{a}^2 + 2\norm{b}^2$, and (6) also uses the smoothness of $f_m(\cdot;z_{\tau+1,m})$ (Assumption~\eqref{eq:smooth}), since $g_{\tau+1,m}$ and $\tilde g_{\tau,m}$ are evaluated on the same sample. Step (7) uses Lemma~\ref{lem:xdiff}, Lemma~\ref{lem:local}, and Assumption~\eqref{eq:variance}, applicable because $z_{\tau+1,m}$ is independent of $x_\tau$. Finally, (8) uses that each sum has $t-t_a\le K$ terms, and that for $\tau\ge t_a$ we have $\alpha_\tau\ge\alpha_{t_a}$ and $\beta_{\tau+1}=1/\alpha_{\tau+1}\le1/\alpha_{t_a}$ (note that $\tau+1\ge2$, so the special value $\beta_1=1$ never appears here).

\subsection{Proof of Theorem~\ref{thm:anchorconv}}

We first state the window sums needed below. For $\tau\ge1$ let $\tau_a$ denote the last anchor round up to $\tau$.

\begin{lemma}\label{lem:window}
Let $\alpha_\tau=\tau+1$ and let the anchor rounds be $\{1,K,2K,\dots\}$. Then for every $t\ge1$,
\[
\sum_{\tau=1}^{t}\frac{\alpha_\tau^2}{\alpha_{\tau_a}^2} \le K^3 + 4t \qquad\text{and}\qquad \sum_{\tau=1}^{t}\frac{\alpha_\tau^2}{\alpha_{\tau_a}^3} \le K^3 + \frac{4t}{K}.
\]
\end{lemma}
\begin{proof}
The first window consists of the rounds $\tau\le K-1$, for which $\tau_a=1$ and $\alpha_{\tau_a}=2$. Since $\sum_{\tau=1}^{K-1}\alpha_\tau^2=\sum_{j=2}^{K}j^2\le\frac{K(K+1)(2K+1)}{6}\le K^3$, the first window contributes at most $K^3/4$ to the first sum and at most $K^3/8$ to the second. In every later window $\tau_a\ge K$ and $\tau\le\tau_a+K-1\le 2\tau_a-1$, so $\frac{\alpha_\tau}{\alpha_{\tau_a}}=\frac{\tau+1}{\tau_a+1}<2$ and $\frac{1}{\alpha_{\tau_a}}=\frac{1}{\tau_a+1}<\frac1K$. Hence each such round contributes at most $4$ to the first sum and at most $4/K$ to the second, and there are at most $t$ of them.
\end{proof}

\begin{proof}[Proof of Theorem~\ref{thm:anchorconv}]
Repeating the first display of the proof in Appendix~\ref{app:thm32} up to step (1), and taking expectations,
\begin{align*}
\E\,\alpha_{1:t}\Delta_t &\le \frac{D^2}{2\eta} + \eta\sum_{\tau=1}^{t}\alpha_\tau^2\E\|\epsbar_\tau\|^2 + 2L\eta\sum_{\tau=1}^{t}\alpha_\tau^2\E\Delta_\tau + \sum_{\tau=1}^{t}\alpha_\tau\E\langle\nabla f(x_\tau) - \dbar_\tau, w_\tau - x^*\rangle\\
&\underbrace{\le}_{(1)} \frac{D^2}{2\eta} + \eta\sum_{\tau=1}^{t}\alpha_\tau^2\left(\frac{\omega K^2}{M}\Big(\frac{32L^2D^2}{\alpha_{\tau_a}^2} + \frac{4\sigt^2}{\alpha_{\tau_a}^3} + \frac{4\sigma^2}{\alpha_{\tau_a}^2}\Big) + \frac{\sigt^2}{\alpha_\tau M}\right)\\
&\qquad + 4L\eta\sum_{\tau=1}^{t}\alpha_{1:\tau}\E\Delta_\tau + \frac{D\sigt}{\sqrt{M}}\sum_{\tau=1}^{t}\sqrt{\alpha_\tau}\\
&\underbrace{\le}_{(2)} \frac{D^2}{2\eta} + \frac{\omega K^2}{M}\eta\Big(32L^2D^2(K^3 + 4t) + 4\sigt^2\big(K^3 + \tfrac{4t}{K}\big) + 4\sigma^2(K^3 + 4t)\Big)\\
&\qquad + \frac{\sigt^2}{M}\eta\,\alpha_{1:t}\\
&\qquad + 4L\eta\sum_{\tau=1}^{t}\alpha_{1:\tau}\E\Delta_\tau + \frac{D\sigt}{\sqrt{M}}\sum_{\tau=1}^{t}\sqrt{\alpha_\tau}\\
&\underbrace{\le}_{(3)} \frac{D^2}{2\eta} + \frac{\omega K^5\eta}{2M}A + \frac{\omega K^2\eta T}{2M}B + \frac{\sigt^2}{M}\eta\,\alpha_{1:T} + \frac{2D\sigt}{\sqrt{M}}T^{3/2} + \frac{1}{2T}\sum_{\tau=1}^{T}\alpha_{1:\tau}\E\Delta_\tau ,
\end{align*}
where (1) uses Theorem~\ref{thm:anchorerror}, Lemmas~\ref{lem:selfbound} and~\ref{lem:alpha} for the third term, and, for the bias term, Lemma~\ref{lem:anchorunbiased} followed by Cauchy--Schwarz, Jensen's inequality and Lemma~\ref{lem:cross}, exactly as in step (2) of Appendix~\ref{app:thm32}. Step (2) is Lemma~\ref{lem:window}. Finally, (3) collects terms with $A = 64L^2D^2 + 8\sigt^2 + 8\sigma^2$ and $B = 256L^2D^2 + \frac{32\sigt^2}{K} + 32\sigma^2$, uses $t\le T$ and $\sum_{\tau=1}^T\sqrt{\alpha_\tau}\le2T^{3/2}$, and uses $\eta\le\frac{1}{8TL}$. Note that no $\|\nabla f\|^2$ term arises from compression, so the step-size condition does not depend on $\omega$. Applying Lemma~\ref{lem:seq},
\[
\E\,\alpha_{1:T}\Delta_T\le\frac{D^2}{\eta}+\frac{\omega K^5\eta}{M}A+\frac{\omega K^2\eta T}{M}B+\frac{2\sigt^2}{M}\eta\,\alpha_{1:T}+\frac{4D\sigt}{\sqrt M}T^{3/2},
\]
and dividing by $\alpha_{1:T}\ge\frac{T^2}{2}$,
\[
\E\Delta_T \le \frac{2D^2}{\eta T^2} + \frac{2\omega K^5 A}{MT^2}\eta + \frac{2\omega K^2 B}{MT}\eta + \frac{2\sigt^2}{M}\eta + \frac{8D\sigt}{\sqrt{MT}} .
\]
With $\eta = \min\Big\{\frac{1}{8TL}, \frac{D}{K^{2.5}}\sqrt{\frac{M}{\omega A}}, \frac{D}{K}\sqrt{\frac{M}{\omega TB}}, \frac{D}{\sigt T}\sqrt{\frac{M}{2}}\Big\}$, bounding $\frac1\eta$ by the sum of the reciprocals of the four entries and each other occurrence of $\eta$ by the corresponding entry, as in Appendix~\ref{app:thm32}, we obtain
\[
\E\Delta_T \le \frac{16D^2L}{T} + \frac{4DK^{2.5}\sqrt{\omega A}}{T^2\sqrt{M}} + \frac{4DK\sqrt{\omega B}}{T^{1.5}\sqrt{M}} + \frac{3\sqrt{2}D\sigt}{T\sqrt{M}} + \frac{8D\sigt}{\sqrt{MT}},
\]
which is the claim.
\end{proof}

\section{Anchored Compression with Gamma Projection}\label{app:gamma}

Algorithm~\ref{alg:gamma} is the variant of Algorithm~\ref{alg:anchor} that we run in the heterogeneous experiments (Section~\ref{sec:hetexp}). In a non-anchor round, worker $m$ removes from its estimator the component along its own anchor and compresses only what is left. It computes
\[
\gamma_{t,m}=\frac{\langle d_{t,m},d_{t_a,m}\rangle}{\|d_{t_a,m}\|^2},
\]
with $\gamma_{t,m}=0$ if $d_{t_a,m}=0$, and sends $C(d_{t,m}-\gamma_{t,m}d_{t_a,m})$ together with the scalar $\gamma_{t,m}$ at full precision. The vector $\gamma_{t,m}d_{t_a,m}$ is the orthogonal projection of $d_{t,m}$ onto the line spanned by $d_{t_a,m}$, so the compressor only sees the part of $d_{t,m}$ that is orthogonal to the anchor. The server adds $\gamma_{t,m}d_{t_a,m}$ back for each worker. Since $\gamma_{t,m}$ differs from worker to worker, the server must store the anchor of every worker, $M$ vectors in total, whereas Algorithm~\ref{alg:anchor} stores only their average. The extra communication is one scalar per worker per round.

\paragraph{Why project.} Anchoring works when the estimator changes slowly, so that $d_{t,m}-d_{t_a,m}$ is small. When the estimator changes a lot within a window, the anchor becomes stale and the difference grows, and with it the compression noise, which scales with the squared norm of the compressed vector. This happens mainly at the beginning of training, where the query points move quickly and the length of the estimator changes considerably from round to round. A change in length alone already makes the plain difference large. For example, if $d_{t,m}=\frac12 d_{t_a,m}$, then $d_{t,m}-d_{t_a,m}=-\frac12 d_{t_a,m}$ is as long as $d_{t,m}$ itself. The projection rescales the anchor before subtracting it. It removes everything along the anchor's direction and leaves only the change in direction to the compressor, which in this example is nothing. By \eqref{eq:gammamin} below, the compressed vector is never longer than either $d_{t,m}-d_{t_a,m}$ or $d_{t,m}$.

\begin{algorithm}[h]
\caption{Anchored compression with gamma projection}\label{alg:gamma}
\begin{algorithmic}[1]
\STATE \textbf{Input:} initial point $x_1\in\K$, step size $\eta$, unbiased compressor $C$, weights $\{\alpha_t\}_t$, corrected-momentum weights $\{\beta_t\}_t$ with $\beta_1=1$, anchor period $K$. Set $w_1 = x_1$, $x_0 = x_1$. The index $t_a$ marks the last anchor round.
\FOR{$t=1$ \TO $T$}
\FOR{$m=1$ \TO $M$ \textbf{in parallel}}
\STATE Sample $z_{t,m}\sim\D_m$
\STATE Compute $g_{t,m} = \nabla f_m(x_t; z_{t,m})$
\STATE Compute $\tilde g_{t-1,m} = \nabla f_m(x_{t-1}; z_{t,m})$
\STATE Compute $d_{t,m} = g_{t,m} + (1-\beta_t)(d_{t-1,m} - \tilde g_{t-1,m})$
\IF{$t \bmod K = 0$ or $t = 1$}
\STATE Update the anchor $d_{t_a,m} = d_{t,m}$ (and $t_a = t$)
\STATE Send $v_{t,m} = d_{t,m}$ \hfill $\triangleright$ full precision
\ELSE
\STATE Compute $\gamma_{t,m} = \langle d_{t,m},d_{t_a,m}\rangle/\|d_{t_a,m}\|^2$ ($\gamma_{t,m}=0$ if $d_{t_a,m}=0$)
\STATE Send $v_{t,m} = C(d_{t,m} - \gamma_{t,m} d_{t_a,m})$ and $\gamma_{t,m}$ \hfill $\triangleright$ compressed residual
\ENDIF
\ENDFOR
\IF{$t \bmod K = 0$ or $t = 1$}
\STATE Server stores the anchor of every worker, $d_{t_a,m} = v_{t,m}$ for $m=1,\dots,M$
\STATE Server computes $\dbar_t = \frac{1}{M}\sum_{m=1}^{M} v_{t,m}$
\ELSE
\STATE Server computes $\dbar_t = \frac{1}{M}\sum_{m=1}^{M} \gamma_{t,m}d_{t_a,m} + \frac{1}{M}\sum_{m=1}^{M} v_{t,m}$
\ENDIF
\STATE Server computes $w_{t+1} = \Pi_{\K}(w_t - \eta\alpha_t\dbar_t)$
\STATE Server updates the query point $x_{t+1} = \frac{\alpha_{1:t}}{\alpha_{1:t+1}}x_t + \frac{\alpha_{t+1}}{\alpha_{1:t+1}}w_{t+1}$ and broadcasts it
\ENDFOR
\STATE \textbf{Output:} $x_{T}$
\end{algorithmic}
\end{algorithm}

\paragraph{The projection.} The coefficient $\gamma_{t,m}$ minimizes the parabola $c\mapsto\|d_{t,m}-c\,d_{t_a,m}\|^2=\|d_{t,m}\|^2-2c\langle d_{t,m},d_{t_a,m}\rangle+c^2\|d_{t_a,m}\|^2$, whose minimum value is $\|d_{t,m}\|^2-\langle d_{t,m},d_{t_a,m}\rangle^2/\|d_{t_a,m}\|^2=(1-\cos^2\theta_{t,m})\|d_{t,m}\|^2$, where $\theta_{t,m}$ is the angle between $d_{t,m}$ and $d_{t_a,m}$. Taking $c=1$ and $c=0$ gives
\begin{equation}\label{eq:gammamin}
\|d_{t,m}-\gamma_{t,m}d_{t_a,m}\|^2=(1-\cos^2\theta_{t,m})\|d_{t,m}\|^2\le\min\big\{\|d_{t,m}-d_{t_a,m}\|^2,\ \|d_{t,m}\|^2\big\}.
\end{equation}
The compressed vector is therefore never longer than the one Algorithm~\ref{alg:anchor} compresses ($c=1$), nor than the one Algorithm~\ref{alg:cmu2} compresses ($c=0$).

\paragraph{Unbiasedness.} Lemma~\ref{lem:anchorunbiased} holds for Algorithm~\ref{alg:gamma} as well. In an anchor round $\dbar_\tau=\frac1M\sum_m d_{\tau,m}$ exactly. Otherwise, $\gamma_{\tau,m}$ is a function of $d_{\tau,m}$ and $d_{t_a,m}$, so $\gamma_{\tau,m}d_{t_a,m}$ is fixed given $\F_{\tau-1}$, the round-$\tau$ samples and the anchors, and
\[
\E[\dbar_\tau\mid\cdot\,]=\frac1M\sum_{m=1}^M\big(\gamma_{\tau,m}d_{t_a,m}+d_{\tau,m}-\gamma_{\tau,m}d_{t_a,m}\big)=\frac1M\sum_{m=1}^M d_{\tau,m}.
\]
The rest follows the proof of Lemma~\ref{lem:unbiased}.

\begin{theorem}\label{thm:gammaerror}
Under the assumptions of Theorem~\ref{thm:anchorerror}, Algorithm~\ref{alg:gamma} satisfies the error bound of Theorem~\ref{thm:anchorerror}.
\end{theorem}
\begin{proof}
In an anchor round the claim follows from Lemma~\ref{lem:cross}, as for Algorithm~\ref{alg:anchor}. Otherwise, write $u_{t,m}:=d_{t,m}-\gamma_{t,m}d_{t_a,m}$ for the vector that worker $m$ compresses. Then
\begin{align*}
\E\|\epsbar_t\|^2 &= \E\norm{\frac{1}{M}\sum_{m=1}^{M}\Big(\gamma_{t,m}d_{t_a,m} + C(d_{t,m} - \gamma_{t,m}d_{t_a,m}) - \nabla f_m(x_t)\Big)}^2\\
&= \E\norm{\frac{1}{M}\sum_{m=1}^{M}\big(C(u_{t,m}) - u_{t,m}\big) + \frac{1}{M}\sum_{m=1}^{M}\epsilon_{t,m}}^2\\
&\underbrace{=}_{(1)} \frac{1}{M^2}\sum_{m=1}^{M}\E\|C(u_{t,m})-u_{t,m}\|^2 + \E\norm{\frac{1}{M}\sum_{m=1}^{M}\epsilon_{t,m}}^2\\
&\underbrace{\le}_{(2)} \frac{\omega}{M^2}\sum_{m=1}^{M}\E\|d_{t,m} - \gamma_{t,m}d_{t_a,m}\|^2 + \frac{\sigt^2}{\alpha_t M}\\
&\underbrace{\le}_{(3)} \frac{\omega}{M^2}\sum_{m=1}^{M}\E\|d_{t,m} - d_{t_a,m}\|^2 + \frac{\sigt^2}{\alpha_t M}\\
&\underbrace{\le}_{(4)} \frac{32\omega K^2L^2D^2}{\alpha_{t_a}^2M} + \frac{4\omega K^2}{\alpha_{t_a}^2M}\Big(\frac{\sigt^2}{\alpha_{t_a}} + \sigma^2\Big) + \frac{\sigt^2}{\alpha_t M}.
\end{align*}
\end{proof}
Here (1) holds because, conditioned on $\F_{t-1}$, the round-$t$ samples and the anchors, the vectors $\gamma_{t,m}d_{t_a,m}$ are fixed, so the compression noises have zero mean and are independent across workers. Step (2) is \eqref{eq:unbiased} together with Lemma~\ref{lem:cross}. Step (3) is \eqref{eq:gammamin} with $c=1$. After step (3) the expression is the one obtained after step (2) in the proof of Theorem~\ref{thm:anchorerror}, and steps (3) to (8) of that proof give (4).

\paragraph{Convergence.} The proof of Theorem~\ref{thm:anchorconv} uses Algorithm~\ref{alg:anchor} only through the error bound of Theorem~\ref{thm:anchorerror} and through Lemma~\ref{lem:anchorunbiased}. Both hold for Algorithm~\ref{alg:gamma}, so the rest of the proof follows that of Algorithm~\ref{alg:anchor}, and Algorithm~\ref{alg:gamma} satisfies the guarantee of Theorem~\ref{thm:anchorconv} with the same step size.

The bound does not show the benefit of the projection, because step (3) replaces $(1-\cos^2\theta_{t,m})\|d_{t,m}\|^2$ by $\|d_{t,m}-d_{t_a,m}\|^2$. The benefit appears when $d_{t,m}$ keeps roughly the direction of its anchor while its length changes. Then $(1-\cos^2\theta_{t,m})\|d_{t,m}\|^2$ is much smaller than $\|d_{t,m}-d_{t_a,m}\|^2$, and the compression noise is smaller accordingly.

\section{Additional Results ($M=4$)}\label{app:extra}

We report the per-level results for all tested compression levels at $M=4$.

\subsection{Convex Setting (MNIST)}\label{app:mnist}

\begin{figure}[h]
\centering
\includegraphics[width=0.82\linewidth]{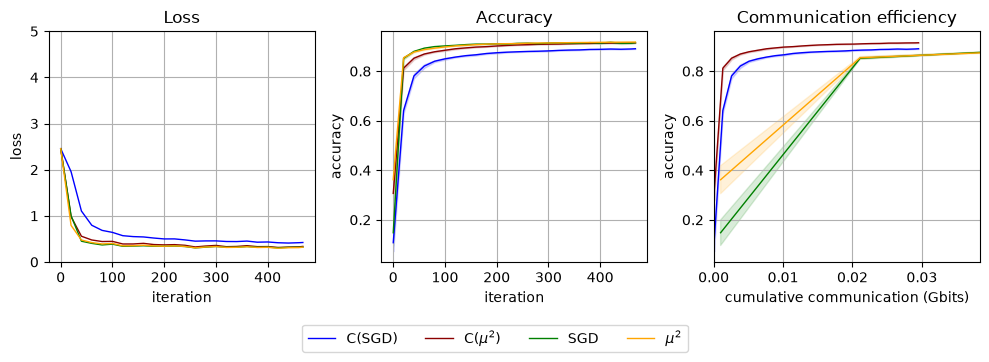}
\caption{Convex setting (MNIST, $M=4$), QSGD at $s=2$. Training loss (left), test accuracy versus iteration (center), and test accuracy versus cumulative uplink communication (right). Averaged over three seeds.}
\label{fig:mnistqsgd}
\end{figure}
\clearpage

\begin{figure}[h]
\centering
\includegraphics[width=0.82\linewidth]{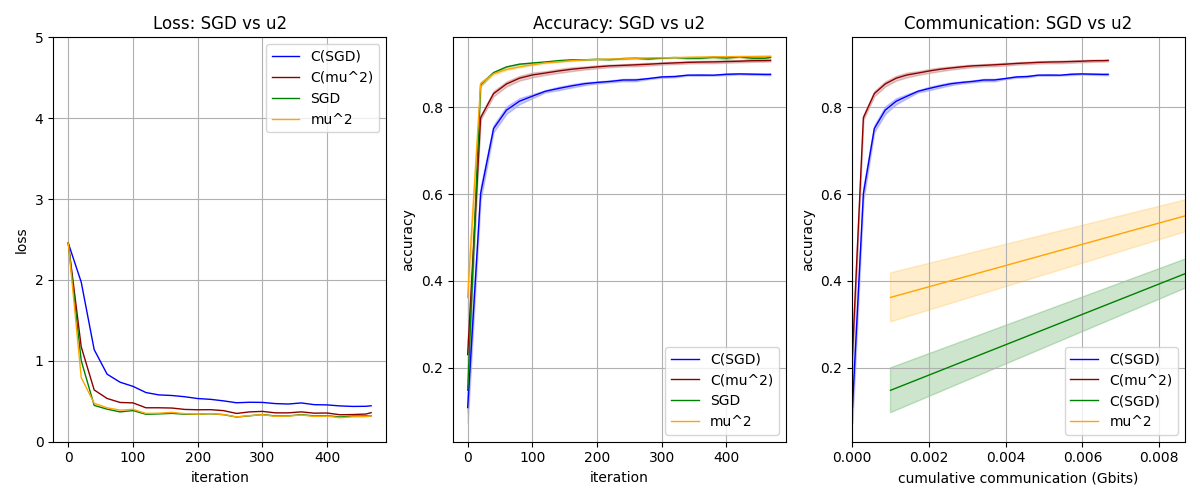}\\
\includegraphics[width=0.82\linewidth]{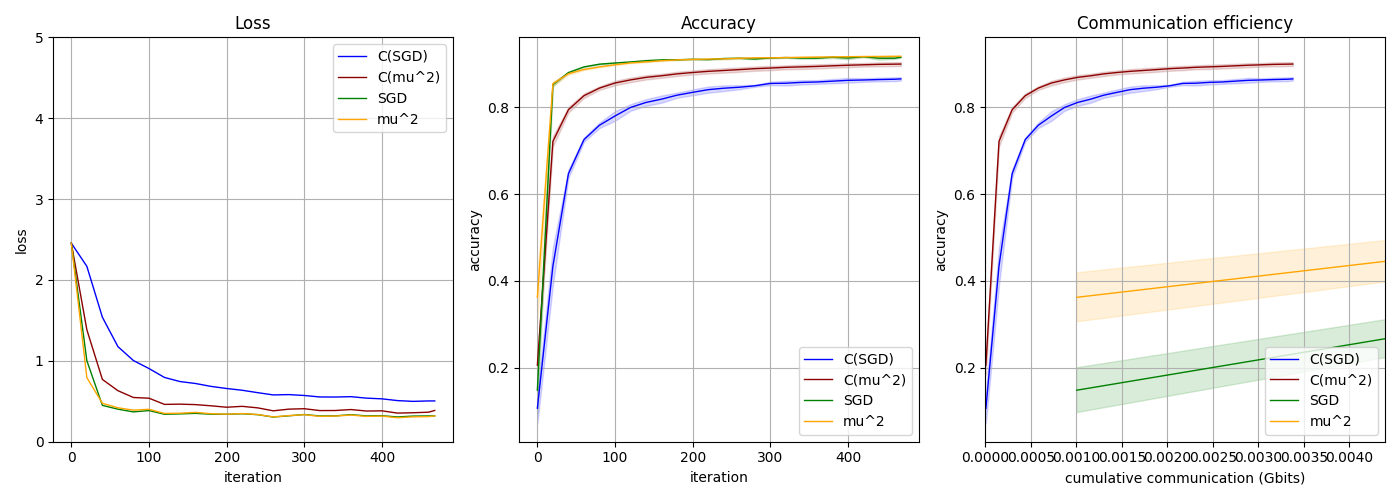}\\
\includegraphics[width=0.82\linewidth]{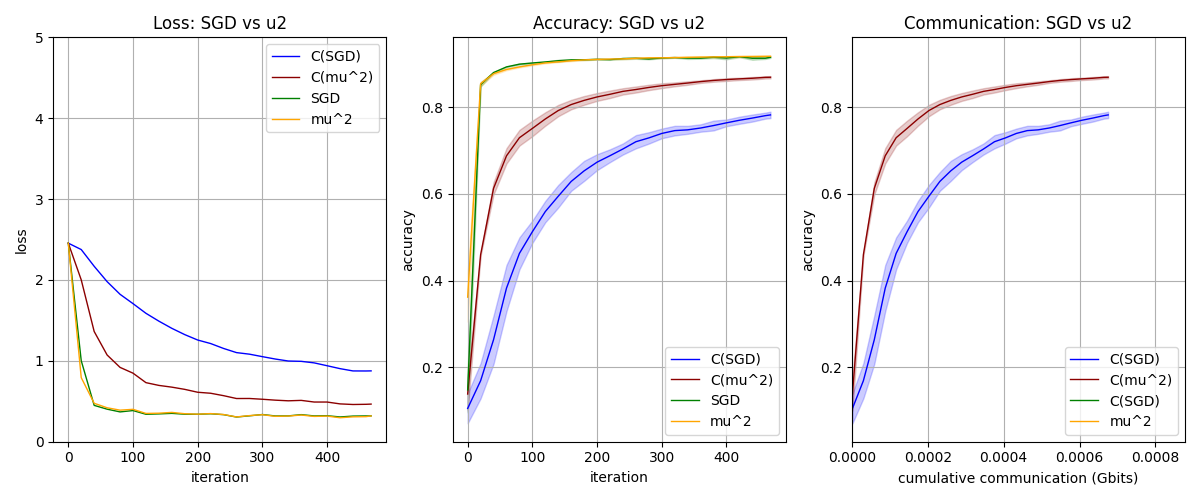}
\caption{Convex setting (MNIST, $M=4$), Rand-$k$ at $1\%$, $0.5\%$, $0.1\%$ (top to bottom). Each row shows training loss (left), test accuracy versus iteration (center), and test accuracy versus cumulative uplink communication (right). Averaged over three seeds.}
\label{fig:mnistrand}
\end{figure}

\subsection{Non-Convex Setting (CIFAR-10)}

\begin{figure}[h]
\centering
\includegraphics[width=0.82\linewidth]{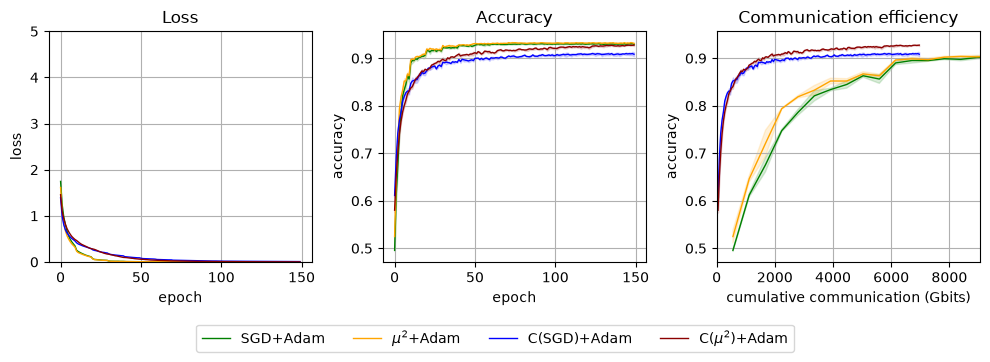}\\
\includegraphics[width=0.82\linewidth]{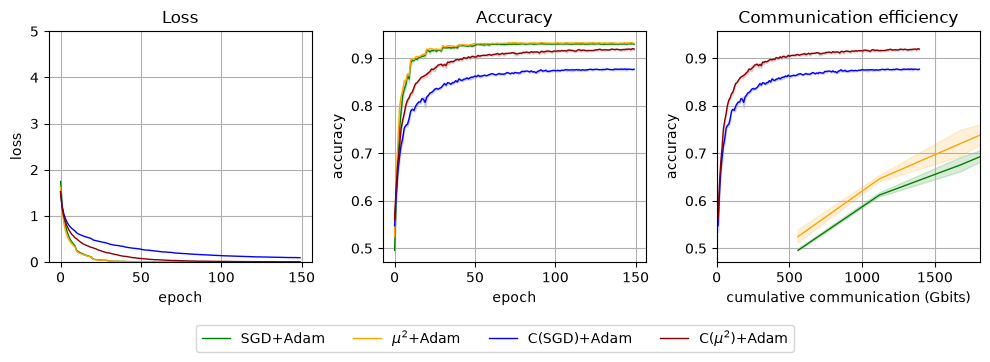}
\caption{Non-convex setting (CIFAR-10, ResNet-18, $M=4$), Rand-$k$ at $5\%$ and $1\%$ (top to bottom). Each row shows training loss (left), test accuracy versus epoch (center), and test accuracy versus cumulative uplink communication (right). Averaged over three seeds.}
\label{fig:cifar}
\end{figure}
\clearpage

\subsection{Non-Convex Setting (Tiny ImageNet)}

\begin{figure}[h]
\centering
\includegraphics[width=0.82\linewidth]{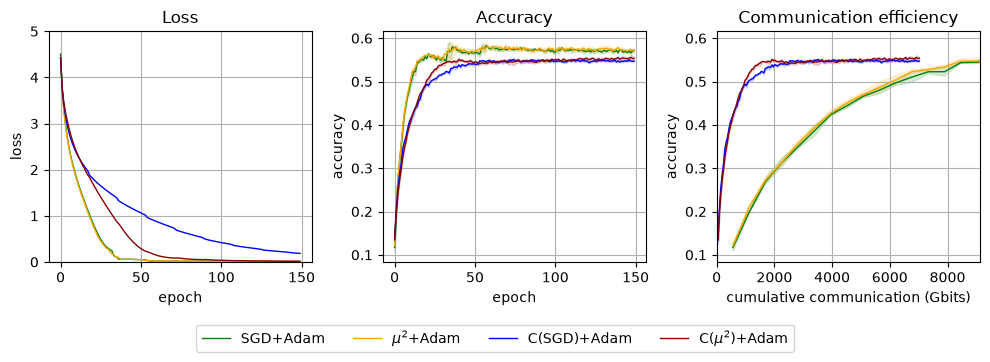}\\
\includegraphics[width=0.82\linewidth]{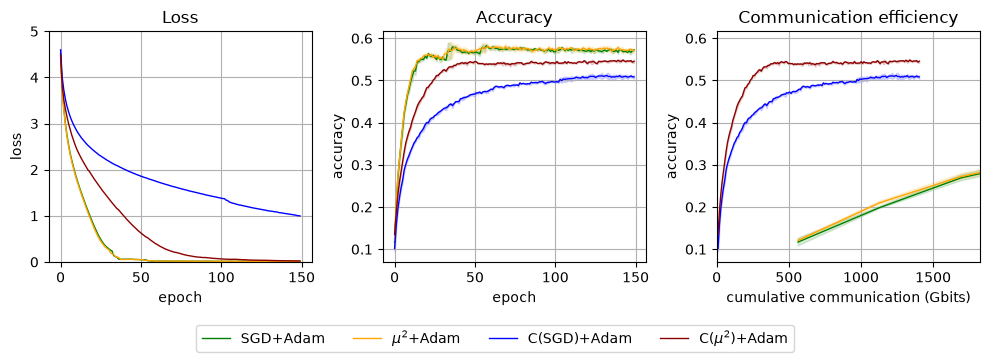}
\caption{Non-convex setting (Tiny ImageNet, ResNet-18, $M=4$), Rand-$k$ at $5\%$ and $1\%$ (top to bottom). Columns as in Figure~\ref{fig:cifar}. Averaged over three seeds.}
\label{fig:tiny}
\end{figure}

\subsection{Experimental Details}\label{app:details}

\paragraph{Setup.}
All homogeneous experiments use $M=4$ workers and three random seeds. The per-worker batch size is 32 on MNIST and CIFAR-10, and 64 on Tiny ImageNet.

\paragraph{Learning rates.}
Learning rates were tuned by grid search over $\{0.1, 0.05, 0.02, 0.01, 0.005, 0.001, 0.0007, 0.0005, 0.0001\}$, selecting the value with the highest final test accuracy. The uncompressed baselines do not depend on the compression level and were tuned once: in the convex setting, $\mutwo$-SGD uses $\eta = 0.1$ and SGD uses $\eta = 0.01$. In the non-convex setting, both use $\eta = 0.005$ for CIFAR-10 and $\eta = 0.001$ for Tiny ImageNet. The compressed methods were tuned separately at each compression level, and the selected values are given in Table~\ref{tab:lr}. Note that Compressed $\mutwo$-SGD tolerates a step size one to two orders of magnitude larger than compressed SGD on MNIST, in line with the stability of $\mutwo$-SGD with respect to the step size \citep{dahan2025do}.

\paragraph{Momentum schedule in the non-convex setting.}
In the non-convex experiments, $\mutwo$-SGD uses $\alpha_t = \sqrt{t}$ and $\beta_t = 1/\alpha_t$, with both momentum parameters floored such that $\frac{\alpha_t}{\alpha_{1:t}}\ge 0.0003$ and $\beta_t\ge 0.05$.

\begin{table}[h]
\caption{Selected learning rates for the compressed methods: MNIST (left), and CIFAR-10 and Tiny ImageNet (right).}
\label{tab:lr}
\centering
\small
\begin{tabular}[t]{lcc}
\toprule
 & \multicolumn{2}{c}{MNIST} \\
\cmidrule(lr){2-3}
Compression & C($\mutwo$) & C(SGD) \\
\midrule
Rand-5\% & 0.1 & 0.005 \\
Rand-2\% & 0.1 & 0.001 \\
Rand-1\% & 0.05 & 0.001 \\
Rand-0.5\% & 0.05 & 0.0005 \\
Rand-0.1\% & 0.01 & 0.0001 \\
\midrule
QSGD $s=3$ & 0.1 & 0.005 \\
QSGD $s=2$ & 0.1 & 0.005 \\
QSGD $s=1$ & 0.1 & 0.001 \\
\bottomrule
\end{tabular}
\hfill
\begin{tabular}[t]{lcccc}
\toprule
 & \multicolumn{2}{c}{CIFAR-10} & \multicolumn{2}{c}{Tiny ImageNet} \\
\cmidrule(lr){2-3}\cmidrule(lr){4-5}
Compression & C($\mutwo$) & C(SGD) & C($\mutwo$) & C(SGD) \\
\midrule
Rand-5\% & 0.001 & 0.001 & 0.001 & 0.0005 \\
Rand-1\% & 0.001 & 0.001 & 0.0005 & 0.001 \\
\bottomrule
\end{tabular}
\end{table}

\section{Heterogeneous Data}\label{app:het}

We compare Algorithm~\ref{alg:cmu2} and the gamma-projection variant of anchored compression (Algorithm~\ref{alg:gamma}, Appendix~\ref{app:gamma}) on CIFAR-10 with heterogeneous workers. The training set is partitioned across $M=16$ workers using a Dirichlet distribution with concentration parameter $0.1$ \citep{hsu2019measuring}, so that each worker holds samples from only a few classes. We train ResNet-18 for 300 epochs with a per-worker batch size of 32, using Rand-$k$ at $5\%$, $2\%$ and $0.5\%$, with the anchor period $K$ of Algorithm~\ref{alg:gamma} set separately for each compression level: $K=121$, $302$ and $1205$, so that the anchor rounds account for roughly a tenth of the total uplink. Both methods use the Adam update of Section~\ref{sec:nonconvex} and the schedule $\alpha_t=\sqrt{t}$, $\beta_t=1/\alpha_t$, without the floors, with learning rates tuned as in Appendix~\ref{app:details}.

Figure~\ref{fig:het} shows that Algorithm~\ref{alg:gamma} reaches a higher final test accuracy than Algorithm~\ref{alg:cmu2} at every compression level, and that it remains ahead against cumulative communication, which includes the full-precision anchor rounds. The gap grows as compression becomes more aggressive: about $3$ points at Rand-$5\%$, $4.5$ points at Rand-$2\%$ and $11$ points at Rand-$0.5\%$. Early in training Algorithm~\ref{alg:cmu2} is ahead, most visibly at Rand-$0.5\%$. This is reminiscent of the first-window cost in the $K^{2.5}/T^2$ term of Theorem~\ref{thm:anchorconv}: while the anchor is still an early, noisy estimator, the compressed difference is not yet small. We note, however, that this non-convex experiment lies outside the regime covered by the theorem.

\begin{figure}[h]
\centering
\includegraphics[width=0.82\linewidth]{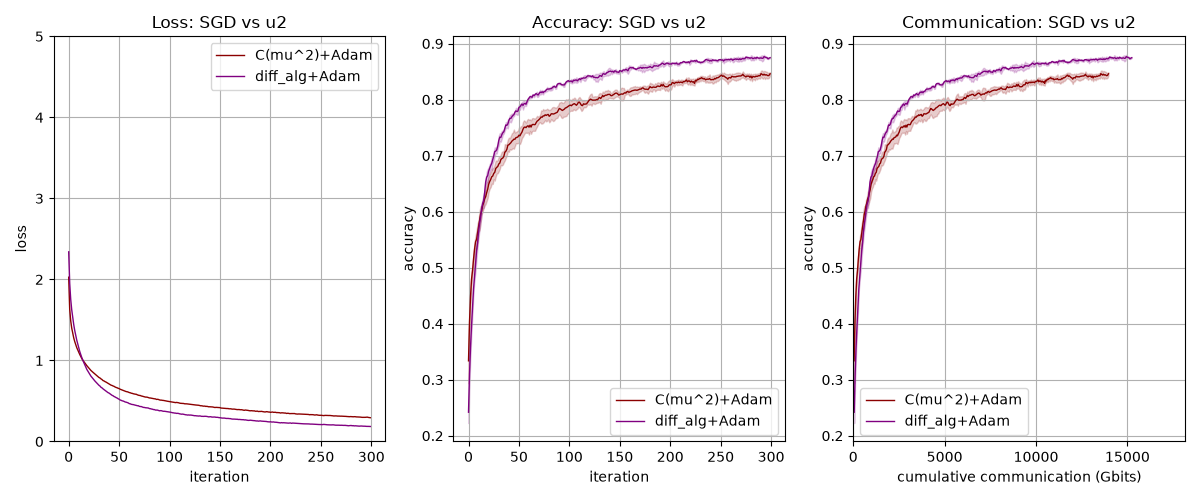}\\
\includegraphics[width=0.82\linewidth]{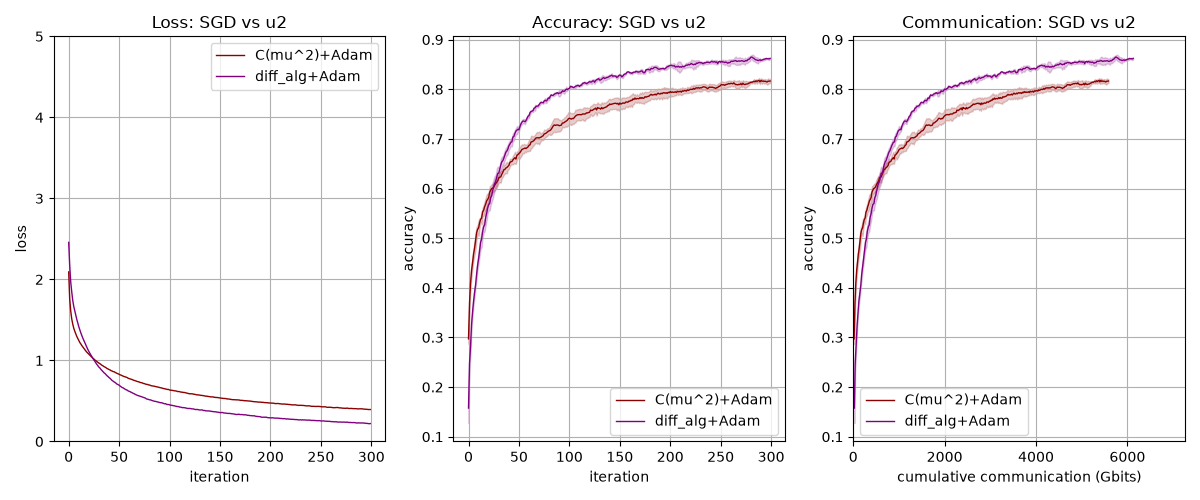}\\
\includegraphics[width=0.82\linewidth]{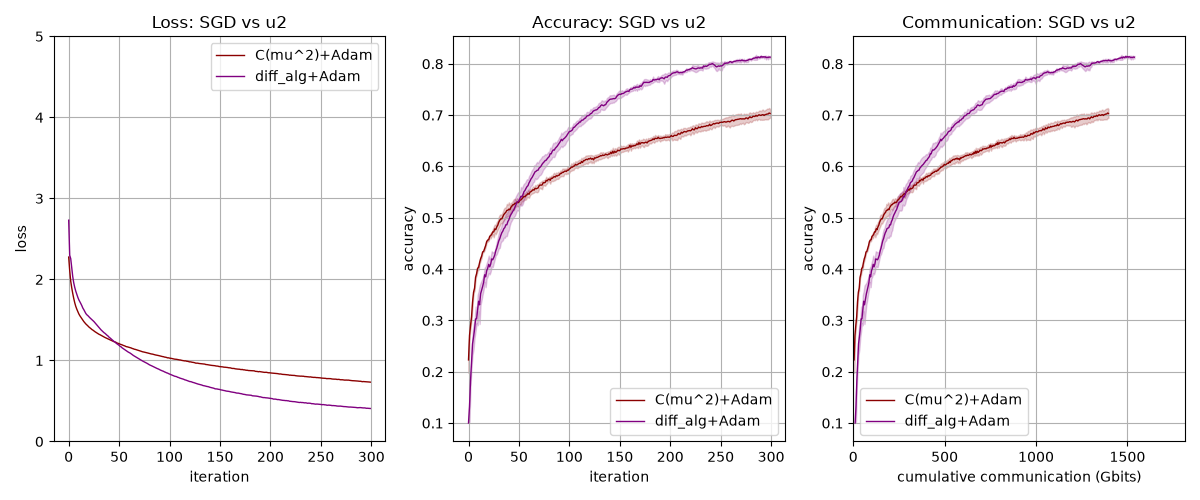}
\caption{Heterogeneous setting (CIFAR-10, ResNet-18, $M=16$). Algorithm~\ref{alg:cmu2} (C($\mutwo$)) versus Algorithm~\ref{alg:gamma} (anchored, with gamma projection) under Rand-$k$ at $5\%$, $2\%$ and $0.5\%$ (top to bottom), with anchor period $K = 121$, $302$ and $1205$ respectively. Each row shows training loss (left), test accuracy versus epoch (center), and test accuracy versus cumulative uplink communication, including the full-precision anchor rounds (right).}
\label{fig:het}
\end{figure}

\end{document}